\documentclass[journal]{IEEEtran}
\usepackage{amsmath,amsfonts,amssymb,booktabs,graphicx,cite,url,array,algorithm,algorithmic,stfloats,placeins,microtype}
\usepackage[hidelinks]{hyperref}
\usepackage{orcidlink}
\DeclareMathOperator{\diag}{diag}
\DeclareMathOperator{\tr}{tr}
\DeclareMathOperator{\clip}{clip}
\DeclareMathOperator{\round}{round}

\AtBeginDocument{\setlength{\abovedisplayskip}{2.4pt plus 1pt minus 1pt}\setlength{\belowdisplayskip}{2.4pt plus 1pt minus 1pt}\setlength{\abovedisplayshortskip}{1.4pt plus 1pt minus 1pt}\setlength{\belowdisplayshortskip}{1.4pt plus 1pt minus 1pt}}
\newcommand{\balancerefs}{}
\providecommand{\IEEEbibitemsep}{0pt}
\renewcommand{\IEEEbibitemsep}{0pt plus 0.2pt}
\let\oldthebibliography\thebibliography
\renewcommand{\thebibliography}[1]{\oldthebibliography{#1}\fontsize{7.0}{7.45}\selectfont\setlength{\itemsep}{0pt}\setlength{\parsep}{0pt}}
\newcommand{\repourl}{\url{https://github.com/HuyHoangLe0201/Levy-PIGNO}}

\begin{document}

\title{\fontsize{22}{26}\selectfont Structure-Preserving Graph Neural Operators\\for Dynamic State Estimation and Rare-Event\\Stability Assessment Under Heavy-Tailed Disturbances}

\author{Huy~Hoang~Le\,\orcidlink{0009-0009-2138-5468}, Guang~Lin\,\orcidlink{0000-0003-3408-847X}, and~Kim-Anh~Nguyen\,\orcidlink{0000-0002-0976-1987}%
\thanks{Guang Lin acknowledges the support of the DARPA MATHBAC program under grant number HR0011-26-3-E152; the National Science Foundation (DMS-2533878, DMS-2053746, DMS-2134209, ECCS-2328241, CBET-2347401, and OAC-2311848); the U.S. Department of Energy (DOE) Office of Science Advanced Scientific Computing Research program (DE-SC0023161) and Fusion Energy Sciences program (DE-SC0024583); and the SciDAC LEADS Institute.}%
\thanks{Huy Hoang Le is with PowerMore Ltd., Da Nang 550000, Vietnam (e-mail: lhhoang@powermore.vn).}%
\thanks{Guang Lin is with the Department of Mathematics, Purdue University, West Lafayette, IN 47907, USA (e-mail: guanglin@purdue.edu).}%
\thanks{Kim-Anh Nguyen is with the Department of Electrical Engineering, University of Science and Technology, the University of Danang, Da Nang 550000, Vietnam (corresponding author, e-mail: nkanh@dut.udn.vn).}}

\maketitle

\begin{abstract}
Heavy-tailed disturbances and sparse synchrophasor measurements complicate dynamic state estimation and short-horizon stability assessment. This paper proposes a structure-preserving probabilistic graph neural operator that reconstructs unmetered generator trajectories and quantifies stability-boundary crossing risk without hidden-state training labels. Parameterizing trajectories in reduced center-of-inertia coordinates enforces discrete kinematic consistency and yields a tractable trajectory density. A two-scale characteristic cross-ratio regularizes jump-index inference under Gaussian noise, while algebraic recalibration accommodates dispatch mismatch. Directional energy probes guide a bounded-weight importance sampler with a cross-fitted control variate whose nominal expectation admits exact evaluation in linear time. Cross-grid experiments show transferable reconstruction, although predictive coverage remains sensitive to network mismatch and finite-window jump-index recovery remains limited. Directional sampling improves crossing-probability estimation under matched computational budgets and improves first-passage-time estimation at matched rollout counts. Propagating posterior uncertainty substantially alters crossing estimates even when reconstructed and oracle states yield similar conditional risks, and state-space coverage calibration does not establish downstream risk calibration. Independent dynamic simulations reveal that the discrimination and operational lead time of contingency screening depend on the operating regime.
\end{abstract}


\section{Introduction}
\IEEEPARstart{A}{s} inverter-based generation expands and synchronous inertia declines, transmission grids experience faster electromechanical transients and non-Gaussian power fluctuations \cite{zhao2019dse,zhao2021roles,schafer2018nongaussian}. Dynamic state estimation (DSE) reconstructs rotor angles and speed deviations from phasor measurement units (PMUs) \cite{zhao2017gmiekf}, yet sparse instrumentation leaves unmetered machines unmeasured and complicates short-horizon stability screening \cite{zhao2019dse,le2026pmu_gno,mester2026ttb}. Wide-area monitoring must track unmetered swings, distinguish impulsive disturbances from sensor anomalies, and prioritize contingencies for time-domain verification \cite{zhao2021roles,tan2025rare}.

Classical DSE filters solve coupled differential-algebraic equations (DAEs) using robust Kalman updates, maximum correntropy filtering, moving horizon estimation, or particle filtering \cite{zhao2017gmiekf,chen2017mckf,rao2003mhe,milano2013sdae}. Decentralized observers lack visibility into unmetered units \cite{zhao2019dse}, whereas centralized estimators suffer equilibrium drift, particle collapse, and miscalibration when inverter-based resources (IBRs) inject alpha-stable bursts \cite{schafer2018nongaussian} alongside dropouts and bad data \cite{zhao2017gmiekf,zhao2021roles,pei2025generative}. Optimization-based smoothers also require repeated linearizations per window and remain sensitive to dispatch shifts \cite{rao2003mhe,zhao2019dse}.

Physics-informed graphical learning and Bayesian averaging strengthen distribution-system state estimation \cite{cao2024pigt}, while neural operators accelerate transient simulation \cite{lu2021deeponet,kovachki2023neural,le2026stiffdae}. Normalizing flows and flow matching support generative state estimation \cite{dinh2017realnvp,lin2026pose,pei2025generative}, and heavy-tailed extensions move beyond Gaussian tails \cite{hickling2025flexible,yang2026htfm,drissi2026levyflow,le2026tailmatched,kindap2026tilting}. Standard generative models assume unconstrained spaces or light tails, violating conservation laws \cite{dinh2017realnvp,jaini2020tails,laszkiewicz2022marginal}, while supervised surrogates require hidden generator states \cite{pei2025generative,le2026pmu_gno}.

Heavy-tailed trajectory inference introduces three coupled difficulties: center-of-inertia (COI) constraints render ambient densities singular \cite{kundur1994power}, Gaussian reconstruction errors obscure jump statistics \cite{koutrouvelis1980regression,neumann2009nonparametric,reiss2013testing}, and direct sampling becomes inefficient for rare crossings of boundaries informed by the potential energy boundary surface (PEBS) \cite{chiang1988foundations,mester2026ttb,tan2025rare}. Our deterministic graph neural operator (GNO) \cite{le2026pmu_gno} reconstructs hidden rotor states from sparse PMUs. The central question studied here is how strongly uncertainty in sparsely observed generator states shifts short-horizon stability risk under heavy-tailed disturbances, and how efficiently that risk can be estimated. Adaptive importance sampling (IS) \cite{uribe2021cross}, defensive mixture proposals \cite{hesterberg1995weighted}, and subset simulation \cite{au2001subset} offer alternatives to direct sampling, while heavy-tailed excursion theory \cite{asmussen2006improved,rhee2019sample,owen2000safe,hartmann2024nonasymptotic} motivates directional proposals and variance-reduction controls. We combine these ideas with two-scale characteristic cross-ratio regularization and algebraic equilibrium recalibration inside one coupled estimation and screening method.

The main contributions are as follows.
\begin{enumerate}
\item A permutation-equivariant probabilistic GNO parameterizes generator trajectories intrinsically on the reduced COI subspace, enforcing discrete kinematic consistency with an analytical trajectory log-determinant.
\item A bounded-weight directional importance sampler pairs stability-boundary probes with a cross-fitted coherent-event control variate whose nominal expectation admits exact evaluation in linear time.
\item Cross-grid and independent dynamic simulations quantify how terminal reconstruction error, posterior spread calibration, and forecast-model discrepancy govern short-horizon stability risk and screening efficiency.
\end{enumerate}

The remainder of this paper formulates the grid model, develops the operator and sampler, evaluates cross-grid and screening performance, and discusses operational scope.

\section{Problem Formulation and Grid DAE Model}

\begin{figure}[!t]
\centering
\includegraphics[width=0.94\columnwidth]{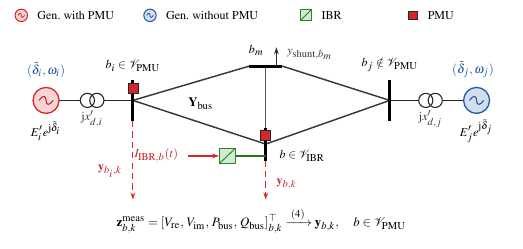}
\caption{Transmission network with sparse terminal PMUs and converter-current injections. Internal rotor states are inferred for generators with and without terminal PMUs.}
\label{fig:sys_model}
\end{figure}

Figure~\ref{fig:sys_model} depicts the $N_b$-bus transmission grid with $N_g$ synchronous generators at buses $\mathcal{B}_G \subset \{0,\dots,N_b-1\}$, converter buses $\mathcal{V}_{\mathrm{IBR}}$ \cite{kundur1994power,milano2013sdae}, and sparse PMUs (Table~\ref{tab:nomenclature}). Let $\mathbf{Y}_{\mathrm{bus}} := \mathbf{Y}_{\mathrm{line}} + \diag(\mathbf{y}_{\mathrm{shunt}})$ and define transient admittances $y'_{d,i} = (\mathrm{j}x'_{d,i})^{-1}$ with $\mathbf{Y}'_d := \diag(\mathbf{y}'_d)$. With incidence matrix $\mathbf{C}_g$, set $\mathbf{Y}_{\mathrm{aug}} := \mathbf{Y}_{\mathrm{bus}} + \mathbf{C}_g \mathbf{Y}'_d \mathbf{C}_g^\top$. Define $\mathbf{M} = [M_1,\dots,M_{N_g}]^\top$, diagonal matrix $\mathbf{M}_d := \diag(\mathbf{M})$, and total inertia $M_{\mathrm{tot}} := \mathbf{1}_{N_g}^\top\mathbf{M}$. Normalized weights $\mathbf{w}_m := \mathbf{M}/M_{\mathrm{tot}}$ define the oblique COI projector $\mathbf{P}_{\mathrm{COI}} := \mathbf{I}_{N_g} - \mathbf{1}_{N_g}\mathbf{w}_m^\top$ onto $\mathcal{H}_{\mathrm{COI}} := \{\tilde{\boldsymbol{\delta}} \in \mathbb{R}^{N_g} \mid \mathbf{w}_m^\top\tilde{\boldsymbol{\delta}} = 0\}$ and COI-relative speeds $\tilde{\boldsymbol{\omega}} := \mathbf{P}_{\mathrm{COI}}\boldsymbol{\omega}$.

% --- Inlined from tab1_nomenclature.tex ---
\begin{table}[!t]
\centering
\footnotesize
\renewcommand{\arraystretch}{0.90}
\setlength{\tabcolsep}{4.0pt}
\caption{Principal notation.}
\label{tab:nomenclature}
\begin{tabular*}{\columnwidth}{@{\extracolsep{\fill}}ll@{}}
\toprule
\textbf{Symbol} & \textbf{Physical or mathematical meaning} \\
\midrule
$N_b, N_g, K, K_f$ & Buses, generators, estimation and forecast steps \\
$\mathbf{Y}_{\mathrm{bus}}, \mathbf{Y}_{\mathrm{aug}}, \mathbf{Y}_{\mathrm{red}}$ & Network, augmented, and reduced admittances \\
$\tilde{\boldsymbol{\delta}}_k, \boldsymbol{\omega}_k, \tilde{\boldsymbol{\omega}}_k$ & COI angles, physical and COI speed deviations \\
$M_i, D_i, x'_{d,i}, E'_i$ & Inertia ($2H_i$, s), damping, reactance, internal voltage \\
\addlinespace[1.5pt]
$\mathbf{P}_{\mathrm{COI}}, \mathcal{H}_{\mathrm{COI}}$ & COI projector and admissible angle subspace \\
$\alpha_i, \gamma_i, \sigma_i$ & Stability index, jump scale, diffusion scale \\
$\Delta\mathbf{u}_k, \mathbf{J}_{\mathrm{path}}$ & Momentum innovations and trajectory Jacobian \\
$p_0, p_Z, q_{\mathrm{BJP}}$ & Scalar, joint nominal, and IS densities \\
\addlinespace[1.5pt]
$\mathcal{B}, \tau_{\mathrm{bdry}}$ & Boundary score and first-passage time \\
$\Phi_{\tau_1,\tau_2}, \mu_{\tau_1,\tau_2}, \overline{P}_g$ & Coherent event, nominal probability, survival \\
$P_{\mathrm{cross}}, P_{\mathrm{marg}}$ & Conditional and posterior-marginal crossing risks \\
\bottomrule
\end{tabular*}
\end{table}
% --- End tab1_nomenclature.tex ---

Internal voltages $\mathbf{E}_{\mathrm{int}}(\tilde{\boldsymbol{\delta}}(t))$ have entries $E'_i e^{\mathrm{j}\tilde{\delta}_i(t)}$. With zero-mean symmetric stable injections $\mathbf{I}_{\mathrm{IBR}}(t)$ (index $\alpha_{\mathrm{IBR}}$, scaled by $\Delta t^{1/\alpha_{\mathrm{IBR}}}$ per step), they satisfy
\begin{align}
\mathbf{Y}_{\mathrm{aug}}\mathbf{V}_{\mathrm{bus}}(t) &= \mathbf{C}_g \mathbf{Y}'_d \mathbf{E}_{\mathrm{int}}(\tilde{\boldsymbol{\delta}}(t)) + \mathbf{I}_{\mathrm{IBR}}(t), \label{eq:kcl_dae} \\
P_{e,i}(\tilde{\boldsymbol{\delta}}, \mathbf{V}_{\mathrm{bus}}) &= \frac{E'_i}{x'_{d,i}}\big(V_{\mathrm{re},b_i}\sin\tilde{\delta}_i - V_{\mathrm{im},b_i}\cos\tilde{\delta}_i\big), \label{eq:pe_dae}
\end{align}
where generator $i$ connects to bus $b_i \in \mathcal{B}_G$. When the bus voltage vector $\mathbf{V}_{\mathrm{bus}}$ is determined algebraically by \eqref{eq:kcl_dae}, we write $P_{e,i}(\tilde{\boldsymbol{\delta}})$ for brevity. The swing dynamics then evolve as
\begin{equation}\label{eq:swing_sde}
\begin{aligned}
\mathrm{d}\tilde{\delta}_i(t) &= \omega_{\mathrm{b}}\,\tilde{\omega}_i(t)\,\mathrm{d}t, \\
M_i\,\mathrm{d}\omega_i(t) &= \big(P_{m,i} - P_{e,i} - D_i\omega_i(t) + r_{\psi,i}\big)\,\mathrm{d}t \\
&\quad + \sigma_i\,\mathrm{d}W_{i,t} + \gamma_i\,\mathrm{d}L_{i,t}^{(\alpha_i)}.
\end{aligned}
\end{equation}
Here $\omega_{\mathrm{b}} = 2\pi f_0$ is the synchronous angular frequency ($f_0 = 60$~Hz), and $\omega_i(t)$ is the per-unit (p.u.) rotor speed deviation. Over $K_f$ resampled steps of $\Delta t = 0.02$~s, the forecast horizon is $T_f = K_f\Delta t = 0.16$~s. Parameters $M_i = 2H_i$ (s), $P_{m,i}$, and $D_i$ denote inertia, mechanical power, and damping, with bounded drift $r_{\psi,i}$. Stochastic forcing combines Wiener terms $W_{i,t}$ with symmetric L\'evy jumps $L_{i,t}^{(\alpha_i)}$ of index $\alpha_i \in (1, 2)$ and scale $\gamma_i$, simulated via Chambers--Mallows--Stuck sampling \cite{chambers1976simulating}. Simulated PMU phasors follow the COI reference frame aligned with $\tilde{\boldsymbol{\delta}}$; field deployment references phasors to a metered bus or estimates common rotation $\theta_{\mathrm{COI}}(t)$. PMU buses $\mathcal{V}_{\mathrm{PMU}}$ are sampled over $k = 0,\dots,K$. Under dropouts $m_{b,k}$, noise $\boldsymbol{\epsilon}^{\mathrm{meas}}_{b,k}$, and bad data $\mathbf{o}^{\mathrm{bad}}_{b,k}$, measurements obey
\begin{equation}\label{eq:pmu_obs}
\begin{aligned}
\mathbf{z}^{\mathrm{meas}}_{b,k} &:= [V_{\mathrm{re},b,k},\, V_{\mathrm{im},b,k},\, P_{\mathrm{bus},b,k},\, Q_{\mathrm{bus},b,k}]^\top, \\
\mathbf{y}_{b,k} &= m_{b,k}\big(\mathbf{z}^{\mathrm{meas}}_{b,k} + \boldsymbol{\epsilon}^{\mathrm{meas}}_{b,k} + \mathbf{o}^{\mathrm{bad}}_{b,k}\big).
\end{aligned}
\end{equation}
From \eqref{eq:pmu_obs}, the operator reconstructs trajectories obeying \eqref{eq:kcl_dae}--\eqref{eq:swing_sde}, estimates disturbance parameters, and forecasts crossings over $T_f$ \cite{chiang1988foundations,mester2026ttb}.

\section{Structure-Preserving Graph Neural Operator Architecture}

\begin{figure}[!t]
\centering
\includegraphics[width=0.92\columnwidth]{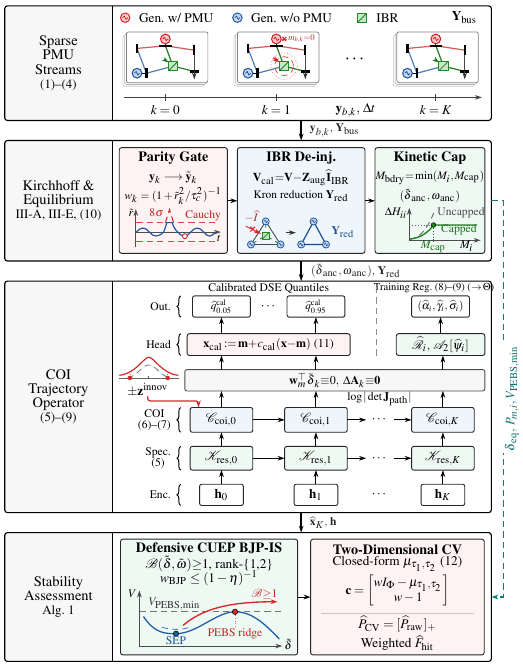}
\caption{L\'evy-PIGNO architecture combining Kirchhoff gating, kinetic-capped initialization, equivariant transport, and COI-preserving reconstruction for disturbance identification and stability screening.}
\label{fig:arch}
\end{figure}

Figure~\ref{fig:arch} summarizes the physics-informed GNO (PIGNO), denoted L\'evy-PIGNO, linking sparse PMU processing and COI-constrained inference to Section~IV.

\subsection{Kirchhoff Gating and Kinetic-Capped Initialization}

Input processing combines gating, initialization, and kinetic conditioning. Temporal Cauchy gating suppresses outliers before bus attention, while $\mathbf{Y}_{\mathrm{bus}}$ parity checks and a boundary gate attenuate converter errors by shrinking two-sided outliers and down-weighting dropout neighbors.

Gated measurements initialize a Laplace anchor $(\tilde{\boldsymbol{\delta}}_{\mathrm{anc},0:K},\allowbreak\, \boldsymbol{\omega}_{\mathrm{anc},0:K})$ and spread $\boldsymbol{\sigma}_{\mathrm{anc},0:K}$ via analytical Jacobians, harmonic smoothing, and Kron resolvents \cite{le2026resolvent}. Endpoint velocity rows add $(0.05 M_i/(\omega_{\mathrm{b}}\Delta t))^2$ Hessian curvature on boundary angle increments, which can overdamp endpoint speeds for high-inertia machines relative to measurement terms. Capping boundary inertia in the second (spectral) pass at $\mathbf{M}_{\mathrm{bdry}} := \min(\mathbf{M}, M_{\mathrm{cap}})$ ($M_{\mathrm{cap}} = 13.5$~s) leaves lower-inertia machines unaffected and preserves physical inertia $\mathbf{M}$ in the rollout.

A final double-precision Gauss--Newton pass (up to eight steps) removes window-mean Taylor bias if its COI step is below $10^{-4}$~rad. Self-calibration applies deadzone 0.22, scales initial speeds by $1/\sqrt{\omega_{\mathrm{b}}}$, and tempers spread above 0.035 at slope 22.0 (floor 0.60). Parameter heads output $\widehat{\alpha}_i \in (1.10, 1.98)$ alongside $\widehat{\gamma}_i \in (0.015, 0.365)$ and $\widehat{\sigma}_i \in [e^{-5.5}, 1]$.

\subsection{Equivariant and Invertible Graph Flows}

Encoder context $\mathbf{h}$ aggregates $\operatorname{arcsinh}$-compressed bus deviations and generator features. Independent auxiliary innovation draws follow scalar density $p_0(z) := (1 - \pi)\mathcal{N}(z; 0, 1) + \pi\,t_\nu(z)$ ($\nu = 1.5$ and $\pi = 0.85$ \cite{hickling2025flexible}) alongside initial Gaussian draws.

An invertible flow $g_\Theta(\mathbf{z}; \mathbf{h})$ alternates temporal convolutional and Chebyshev spectral couplings built from weights $W_{ij}^{\mathrm{EM}} := (E'_i E'_j / \sqrt{M_i M_j}) |Y_{\mathrm{red},ij}|$ ($i \neq j$). Using $\mathbf{D}_{\mathrm{EM}} := \diag(\mathbf{W}^{\mathrm{EM}}\mathbf{1}_{N_g})$, we normalize the coupling graph as $\widehat{\mathbf{A}}_{\mathrm{sym}} := \mathbf{D}_{\mathrm{EM}}^{-1/2}\mathbf{W}^{\mathrm{EM}}\mathbf{D}_{\mathrm{EM}}^{-1/2}$. With $T_2(\widehat{\mathbf{A}}_{\mathrm{sym}}) = 2\widehat{\mathbf{A}}_{\mathrm{sym}}^2 - \mathbf{I}_{N_g}$, layer $\ell$ applies
\begin{equation}\label{eq:spectral_layer}
\begin{aligned}
\mathbf{G}_\ell &:= \mathbf{I}_{N_g} + \beta_{1,\ell}\widehat{\mathbf{A}}_{\mathrm{sym}} + \beta_{2,\ell}T_2(\widehat{\mathbf{A}}_{\mathrm{sym}}), \\
\mathbf{T}_\ell(\mathbf{v}_\ell) &= \mathbf{D}_\ell^{1/2}\mathbf{G}_\ell\mathbf{D}_\ell^{1/2}\mathbf{v}_\ell,
\end{aligned}
\end{equation}
with zero-sum diagonal log-scales ($\det \mathbf{D}_\ell = 1$) and $|\beta_{1,\ell}| + |\beta_{2,\ell}| \le 0.65$. Every eigenvalue $\lambda_m \in [-1, 1]$ of $\widehat{\mathbf{A}}_{\mathrm{sym}}$ maps to $\mu_{\ell,m} = 1 + \beta_{1,\ell}\lambda_m + \beta_{2,\ell}T_2(\lambda_m) \ge 0.35$ for $\mathbf{G}_\ell$. Since $\mathbf{G}_\ell, \mathbf{D}_\ell \succ 0$ and $\det\mathbf{D}_\ell = 1$, layer \eqref{eq:spectral_layer} is invertible with log-determinant $\sum_m \log\mu_{\ell,m}$. Importantly, Chebyshev spectral layers \eqref{eq:spectral_layer} and temporal layers act strictly on unconstrained momentum innovations $\mathbf{Z}^{\mathrm{innov}}$, never directly on COI-constrained angles.

For sign-reversal symmetry, estimation couplings pair $\tilde{\mathbf{s}}_\pm := \tilde{\mathbf{s}}(\pm\mathbf{x}_a, \mathbf{h})$ and $\mathbf{t}_\pm := \mathbf{t}(\pm\mathbf{x}_a, \mathbf{h})$. Radial damping $e_p(\mathbf{x}_a) := 1 + (\mathbf{x}_a/R_{\mathrm{env}})^p$ ($R_{\mathrm{env}} = 3.0$) gives even log-scales $\mathbf{s}_{\mathrm{iso}} = \beta_s(\tanh\tilde{\mathbf{s}}_+ + \tanh\tilde{\mathbf{s}}_-)/(2e_4(\mathbf{x}_a))$ and odd translations $\mathbf{t}_{\mathrm{odd}} = (\mathbf{t}_+ - \mathbf{t}_-)/(2e_2(\mathbf{x}_a))$ elementwise. Forecast couplings remain unconstrained. Shared kernels ensure $(\Pi_B, \Pi_G)$ equivariance with $\mathcal{O}(d_h^2)$ parameters.

\subsection{COI-Constrained Trajectory Representation}

The COI projection $\mathbf{P} := \mathbf{P}_{\mathrm{COI}}$ is singular in ambient coordinates. We therefore evaluate the initial angle Jacobian intrinsically on $\mathcal{H}_{\mathrm{COI}}$, where generator relabeling induces an orthogonal change of basis $\mathbf{Q}$, while retaining ambient coordinates for permutation-equivariant diagonal couplings. Let $\mathbf{Q} := \mathbf{Q}_{\mathrm{COI}} \in \mathbb{R}^{N_g \times (N_g - 1)}$ be an orthonormal basis of $\mathcal{H}_{\mathrm{COI}}$, set scaling $\mathbf{E} := \diag(e^{\mathbf{s}_0})$, and define $\mathbf{J}_{\delta,0} := \mathbf{Q}^\top\mathbf{P}\mathbf{E}\mathbf{Q}$. Then the reduced angle log-determinant satisfies (Appendix~A)
\begin{equation}\label{eq:coi_logdet}
\log|\det\mathbf{J}_{\delta,0}| = \mathbf{1}_{N_g}^\top\mathbf{s}_0 + \log\big(\mathbf{w}_m^\top e^{-\mathbf{s}_0}\big).
\end{equation}

At step $k$, scaled innovation $\Delta\mathbf{u}_k$ multiplies the innovation-flow output (Jacobian $\mathbf{J}_{\mathrm{innov}}$) by context-conditioned $\sigma^{\mathrm{innov}}_{i,k} > 0$. Bounded mismatch parameters $(\kappa_{M,i}^{-1},\allowbreak\, \kappa_{D,i},\allowbreak\, \Delta P_{m,i},\allowbreak\, \Delta\boldsymbol{\delta}_{\mathrm{eq}})$ form the effective input $\mathbf{P}_{m,\mathrm{eff}} := \mathbf{P}_m + \mathbf{P}_e(\boldsymbol{\delta}_{\mathrm{eq}} + \Delta\boldsymbol{\delta}_{\mathrm{eq}}) - \mathbf{P}_e(\boldsymbol{\delta}_{\mathrm{eq}}) + \Delta\mathbf{P}_m$. Discretizing \eqref{eq:swing_sde} with \eqref{eq:pe_dae} in reduced trajectory coordinates $(\mathbf{Q}^\top\tilde{\boldsymbol{\delta}}_0, \boldsymbol{\omega}_0, \boldsymbol{\omega}_{1:K})$, each projected drift--kick--drift update applies
\begin{equation*}
\begin{aligned}
\tilde{\boldsymbol{\delta}}_{k-1/2} &= \mathbf{P}\Big(\tilde{\boldsymbol{\delta}}_{k-1} + \frac{\omega_{\mathrm{b}}\Delta t}{2}\boldsymbol{\omega}_{k-1}\Big), \\
\mathbf{a}_{k-1/2} &= \boldsymbol{\kappa}_M^{-1}\odot\mathbf{M}_d^{-1}\big(\mathbf{P}_{m,\mathrm{eff}} - \mathbf{P}_e(\tilde{\boldsymbol{\delta}}_{k-1/2}) \\
&\quad - \boldsymbol{\kappa}_D\odot\mathbf{d}\odot\boldsymbol{\omega}_{k-1}\big), \\
\boldsymbol{\omega}_k &= \boldsymbol{\omega}_{k-1} + \Delta t\,\mathbf{a}_{k-1/2} + \mathbf{M}_d^{-1}\big(\Delta t\,\mathbf{r}_{\psi,k} + \Delta\mathbf{u}_k\big), \\
\tilde{\boldsymbol{\delta}}_k &= \mathbf{P}\Big(\tilde{\boldsymbol{\delta}}_{k-1/2} + \frac{\omega_{\mathrm{b}}\Delta t}{2}\boldsymbol{\omega}_k\Big),
\end{aligned}
\end{equation*}
with damping vector $\mathbf{d} := (D_i)_{i=1}^{N_g}$ (explicitly normalized by $\mathbf{M}_d^{-1}$) and causal residual $\mathbf{r}_{\psi,k}(\tilde{\boldsymbol{\delta}}_{k-1/2},\allowbreak\, \boldsymbol{\omega}_{k-1},\allowbreak\, \mathbf{a}_{k-1/2},\allowbreak\, \mathbf{h})$. Here structure preservation refers strictly to the COI subspace constraint and discrete trapezoidal angle--speed kinematics. Hence $\partial\boldsymbol{\omega}_{1:K}/\partial\Delta\mathbf{u}_{1:K}$ is block lower-triangular with fixed physical inertia blocks $\mathbf{M}_d^{-1}$. Since $\mathbf{w}_m^\top\mathbf{P} = \mathbf{0}^\top$, every projected angle lies in $\mathcal{H}_{\mathrm{COI}}$. Combining the two half-steps via $\mathbf{P}^2 = \mathbf{P}$ yields, for every innovation (Fig.~\ref{fig:arch}),
\begin{equation*}
\Delta\mathbf{A}_k := \tilde{\boldsymbol{\delta}}_k - \tilde{\boldsymbol{\delta}}_{k-1} - \frac{\omega_{\mathrm{b}}\Delta t}{2}(\tilde{\boldsymbol{\omega}}_{k-1} + \tilde{\boldsymbol{\omega}}_k) = \mathbf{0}.
\end{equation*}
The initial-state term $\log|\det\mathbf{J}_{\mathrm{init}}|$ sums the reduced COI angle log-determinants \eqref{eq:coi_logdet} and unconstrained diagonal speed log-determinants $\mathbf{1}_{N_g}^\top\mathbf{s}_\omega$ across the initial heteroscedastic pre-scaling and coupling layers. Pairing these terms with the block-triangular innovation Jacobian gives the path log-determinant in $\mathcal{O}(K)$ time for fixed per-step cost as
\begin{equation}\label{eq:path_logdet}
\begin{aligned}
\log|\det\mathbf{J}_{\mathrm{path}}| &= \log|\det\mathbf{J}_{\mathrm{init}}| + \log|\det\mathbf{J}_{\mathrm{innov}}| \\
&\quad + \sum_{k=1}^{K}\sum_{i=1}^{N_g}\log\sigma^{\mathrm{innov}}_{i,k} - K\log\det\mathbf{M}_d.
\end{aligned}
\end{equation}

\subsection{Variational Training and L\'evy Regularization}

With $D_{\mathrm{dof}} := (2N_g - 1) + N_g K$, define initial latents $\tilde{\mathbf{Z}}_0 := (\boldsymbol{\zeta}_0, \mathbf{z}_\omega) \in \mathbb{R}^{2N_g - 1}$ with $\boldsymbol{\zeta}_0 := \mathbf{Q}^\top\mathbf{P}\mathbf{z}_\delta$ from $\mathbf{z}_\delta, \mathbf{z}_\omega \sim \mathcal{N}(\mathbf{0}, \mathbf{I}_{N_g})$. Then $\boldsymbol{\zeta}_0$ has covariance $\mathbf{Q}^\top\mathbf{P}\mathbf{P}^\top\mathbf{Q}$ independently of $\mathbf{Z}^{\mathrm{innov}} \sim p_0^{\otimes N_g K}$. Conditional on $\mathbf{h}$, the diffeomorphism $\Psi_\Theta(\tilde{\mathbf{Z}}_0, \mathbf{Z}^{\mathrm{innov}}; \mathbf{h})$ maps the fixed product base density $p_{\tilde{Z}}$ onto admissible trajectories. Its reduced differential entropy is $\mathcal{H}(q_\Theta) = -\mathbb{E}[\log p_{\tilde{Z}}(\tilde{\mathbf{Z}}_0, \mathbf{Z}^{\mathrm{innov}})] + \mathbb{E}[\log|\det\mathbf{J}_{\mathrm{path}}|]$. With posterior-averaged penalties $\mathcal{L}_{\mathrm{obs}}^{\mathrm{DAE}}$ and $\mathcal{L}_{\mathrm{prior}}$, dropping constant base-entropy terms and adding forecast and characteristic-function regularizers ($\lambda_{\mathrm{fut}} = 0.4,\, \lambda_{\mathrm{LK}} = 50$) yields
\begin{equation}\label{eq:elbo_loss}
\begin{aligned}
\mathcal{L}_{\mathrm{total}} &= \frac{1}{D_{\mathrm{dof}}}\Big[\mathcal{L}_{\mathrm{obs}}^{\mathrm{DAE}} + \mathcal{L}_{\mathrm{prior}} - \mathbb{E}\log|\det\mathbf{J}_{\mathrm{path}}|\Big] \\
&\quad + \lambda_{\mathrm{fut}}\mathcal{L}_{\mathrm{fut}} + \lambda_{\mathrm{LK}}\big[\mathcal{L}_{\mathrm{ECF}}^{\mathrm{traj}} + \mathcal{L}_{\mathrm{param}}\big].
\end{aligned}
\end{equation}
In \eqref{eq:elbo_loss}, $\mathcal{L}_{\mathrm{obs}}^{\mathrm{DAE}}$ applies Student-$t$ ($\nu_{\mathrm{obs}} = 3.0$) measurement residuals. The penalty $\mathcal{L}_{\mathrm{prior}}$ combines an ambient-coordinate Student-$t$ ($\nu_{\mathrm{prior}} = 4$) initial-state term with normalized Student-$t$ innovation surrogates $t_{\alpha_i}(\Delta u_{i,k}; 0, s_{\mathrm{eff},i})$. Its scale $s_{\mathrm{eff},i} := (\sigma_i^2\Delta t + 2\gamma_i^2\Delta t^{2/\alpha_i})^{1/2}$ matches the Gaussian-limit dispersion of the physical increments while retaining a heavy-tailed Student-$t$ surrogate. Without future labels, $\mathcal{L}_{\mathrm{fut}}$ applies the prior, characteristic-function term, and negative log-determinant to rollout innovations $\Delta\mathbf{U}_{\mathrm{fut}}$; the empirical characteristic function (ECF) trajectory loss $\mathcal{L}_{\mathrm{ECF}}^{\mathrm{traj}}$ treats disturbance parameters as fixed, while the parameter loss $\mathcal{L}_{\mathrm{param}}$ uses stop-gradient innovations.

To isolate L\'evy jumps from Gaussian noise, consider the increment characteristic function $\varphi_i(u)$. Assume independent additive error $\varepsilon^{\mathrm{est}}_{i,k}$ with characteristic factor $\exp(-c_{\mathrm{est}} u^2)$. Define the jump coefficient $a_{\alpha,i} := \gamma_i^{\alpha_i}\Delta t$ and the combined Gaussian coefficient $a_{2,i} := \sigma_i^2\Delta t/2 + c_{\mathrm{est}}$. The negative log-modulus then reads $\psi_i(u) := -\log|\varphi_i(u)| = a_{\alpha,i}|u|^{\alpha_i} + a_{2,i}u^2$. The quadratic annihilator $\mathcal{A}_c[\psi_i](u) := c^2\psi_i(u) - \psi_i(cu)$ \cite{reiss2013testing} cancels $a_{2,i}u^2$. Dividing at $c = 2$ and $c = 1.5$ yields
\begin{equation}\label{eq:cross_ratio}
\begin{aligned}
\mathcal{A}_c[\psi_i](u) &= a_{\alpha,i} |u|^{\alpha_i}(c^2 - c^{\alpha_i}), \\
\mathcal{R}_{2,1.5}^{\mathrm{U}}(\alpha_i) &:= \frac{\mathcal{A}_2[\psi_i](u)}{\mathcal{A}_{1.5}[\psi_i](u)} = \frac{2^2 - 2^{\alpha_i}}{1.5^2 - 1.5^{\alpha_i}}.
\end{aligned}
\end{equation}
For any nonzero frequency $u$ and positive jump scale $\gamma_i$, ratio \eqref{eq:cross_ratio} increases strictly over $\alpha_i \in (1, 2)$, spanning $(2.667, 3.039)$, and uniquely identifies the stability index at the population level \cite{koutrouvelis1980regression,neumann2009nonparametric,reiss2013testing}. The annihilator magnitude then determines $\gamma_i$, while $\sigma_i$ remains confounded with the Gaussian estimation-error scale. Exact cancellation requires a common independent Gaussian error factor; heterogeneous reconstruction errors leave a nonquadratic residual after pooling, while within-window dependence reduces effective sample size. Identified parameters couple indirectly into forecast risk through $(\widehat{\alpha}, \widehat{\gamma}, \widehat{\sigma}) \to (\mathcal{L}_{\mathrm{prior}}, \mathcal{L}_{\mathrm{LK}}) \to \Theta \to q_{\Theta,\mathrm{fut}}$. For each generator $i$, pooling $m$ stop-gradient samples $\{X_{i,r}\}_{r=1}^m$ across windows, posterior draws, and steps defines
\begin{equation*}
\begin{aligned}
\widehat{U}_i(u) &:= \frac{\big|\sum_{r=1}^{m} e^{\mathrm{j}u X_{i,r}}\big|^2 - m}{m(m - 1)}, \\
\widehat{\psi}_i(u) &:= -\frac{1}{2}\log\max\big\{\widehat{U}_i(u),\, 0.02\big\}.
\end{aligned}
\end{equation*}
Let $\widehat{q}_{0.52,i}$ denote the empirical $0.52$-quantile of $|\Delta u_{i,k}|$. We evaluate $\widehat{\psi}_i$ at $\{u_0, 1.5u_0, 2u_0\}$ over 16 base frequencies $u_0 \in [0.22, 0.58]/\widehat{q}_{0.52,i}$. Averaging $\mathcal{A}_2[\widehat{\psi}_i]$ and $\mathcal{A}_{1.5}[\widehat{\psi}_i]$ across base frequencies before dividing yields $\widehat{\mathcal{R}}_i$. We floor the denominator at $10^{-5}$ and clip the ratio to $[2.66, 3.04]$ without altering parameter bounds. Loss $\mathcal{L}_{\mathrm{param}}$ combines this ratio with annihilator, negative log-modulus, and $0.52$-quantile Gil--Pelaez residuals.

\subsection{Algebraic Equilibrium and Spread Calibration}

Under shifted dispatch, we subtract estimated converter currents to isolate generator voltages. Let $w_{\mathrm{IBR},b} \in [0, 1]$ vanish at generator and unobserved buses, with $\mathbf{Z}_{\mathrm{aug}} := \mathbf{Y}_{\mathrm{aug}}^{-1}$. Double-precision de-injection estimates converter currents as $\widehat{I}^{\mathrm{IBR}}_b := w_{\mathrm{IBR},b}(P_{\mathrm{bus},b} - \mathrm{j}Q_{\mathrm{bus},b})/V_{\mathrm{bus},b}^*$. Subtracting their network response yields $\mathbf{V}_{\mathrm{cal}} = \mathbf{V}_{\mathrm{bus}} - \mathbf{Z}_{\mathrm{aug}}\widehat{\mathbf{I}}_{\mathrm{IBR}}$. By \eqref{eq:kcl_dae}, this recovers $\mathbf{Z}_{\mathrm{aug}}\mathbf{C}_g\mathbf{Y}'_d\mathbf{E}_{\mathrm{int}}(\boldsymbol{\delta})$ whenever $\widehat{\mathbf{I}}_{\mathrm{IBR}} = \mathbf{I}_{\mathrm{IBR}}$. Any estimation residual propagates through $\mathbf{Z}_{\mathrm{aug}}$. At iteration $r$, setting $\mathbf{K}_e^{(r)} := \mathbf{K}_{e,\mathrm{psd}}(\boldsymbol{\delta}^{(r)})$ and zeroing observed non-generator power targets, we minimize over $\boldsymbol{\delta} \in \mathcal{H}_{\mathrm{COI}}$
\begin{equation}\label{eq:calib_obj}
\begin{aligned}
\mathcal{J}_r(\boldsymbol{\delta}) &= \frac{1}{2}\big\|\mathbf{y}_{\mathrm{deinj}}(\boldsymbol{\delta}) - \bar{\mathbf{y}}_{\mathrm{cal}}\big\|_{\mathbf{W}_{\mathrm{obs}}}^2 \\
&\quad + \frac{\lambda_0}{2}\|\boldsymbol{\delta} - \boldsymbol{\delta}^{(r)}\|_2^2 + \frac{\lambda_K}{2}\,\boldsymbol{\delta}^\top \mathbf{K}_e^{(r)}\,\boldsymbol{\delta},
\end{aligned}
\end{equation}
where $\mathbf{y}_{\mathrm{deinj}}$ maps angles to de-injected PMU phasors, $\bar{\mathbf{y}}_{\mathrm{cal}}$ is the window-mean calibrated measurement, and $\mathbf{W}_{\mathrm{obs}}$ weights PMU channels. Each step uses analytical PMU Jacobians, reactive weight $w_Q^{\mathrm{eq}} = 0.05$, damping $\lambda_0 = 0.01$, and positive semidefinite synchronizing matrix $\mathbf{K}_{e,\mathrm{psd}}$ ($\lambda_K = 0.022$). A second calibration pass blends a single-pass Laplace anchor at weight $0.75$ and updates $(P_{m,i}, \delta_{\mathrm{eq},i}, V_{\mathrm{PEBS},\min})$ for risk screening from $\mathbf{x}_K := (\tilde{\boldsymbol{\delta}}_K, \boldsymbol{\omega}_K)$ and $\mathbf{h}$.

For cross-grid deployment, a label-free, conformal-inspired leave-one-PMU-out step calibrates posterior spread on unlabeled target windows. Masking each metered generator terminal in turn, for each held-out pair $r$ the operator predicts voltage-angle quantiles $\widehat{q}^{\mathrm{LOO}}_{p,r}$ (noise $\sigma_{\mathrm{meas}}$) against measured angle $y_r^\angle$. Dropping scores above six times their median leaves $n$ ordered scores $s_{(1)} \le \dots \le s_{(n)}$. Let $k_n := \min\{n, \lceil 0.9(n+1)\rceil\}$. With coordinatewise posterior median $\mathbf{m}$, the calibration rule is
\begin{equation}\label{eq:conformal}
\begin{aligned}
s_r &:= \frac{2|y_r^\angle - \widehat{q}^{\mathrm{LOO}}_{0.5,r}|}{\widehat{q}^{\mathrm{LOO}}_{0.95,r} - \widehat{q}^{\mathrm{LOO}}_{0.05,r}}, \qquad c_{\mathrm{cal}} := \max\{1,\, s_{(k_n)}\}, \\
\mathbf{x}_{\mathrm{cal}}^{(j)} &:= \mathbf{m} + c_{\mathrm{cal}}\,(\mathbf{x}^{(j)} - \mathbf{m}).
\end{aligned}
\end{equation}
Spread calibration applies to marginal uncertainty evaluation with angles reprojected onto $\mathcal{H}_{\mathrm{COI}}$; because of the $6\times$ outlier trim and bus-to-rotor covariate shift, it acts as a conformal-inspired heuristic without exact finite-sample guarantees on unmetered generators. Section~V-F evaluates both uncalibrated ($q_{\Theta,K}$) and calibrated ($q_{\Theta,K}^{\mathrm{cal}}$) marginals downstream.

\section{Rare-Event Stability Assessment}

\subsection{Directional Stability-Boundary Crossing}

\begin{figure}[!t]
\centering
\includegraphics[width=0.94\columnwidth]{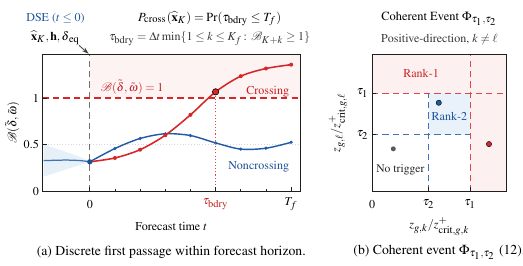}
\caption{Directional stability forecasting and control-event slice: (a) illustrative discrete first-passage paths from reconstructed state, and (b) positive-direction rank-\{1, 2\} union trigger region.}
\label{fig:crossing_mech}
\end{figure}

Figure~\ref{fig:crossing_mech}(a) illustrates conditional screening over $k = 1,\dots,K_f$ from the posterior-mean state $\widehat{\mathbf{x}}_K = (\widehat{\boldsymbol{\delta}}_K, \widehat{\boldsymbol{\omega}}_K)$, context $\mathbf{h}$, and equilibrium $\boldsymbol{\delta}_{\mathrm{eq}}$. Here $\widehat{\boldsymbol{\delta}}_K \in \mathcal{H}_{\mathrm{COI}}$ and $\tilde{\boldsymbol{\omega}}_K = \mathbf{P}\widehat{\boldsymbol{\omega}}_K$. Let $D_{\mathrm{fut}} := N_g K_f$ with joint density $p_Z := p_0^{\otimes D_{\mathrm{fut}}}$. Four distinct laws enter the analysis. The physical stochastic differential equation \eqref{eq:swing_sde} drives DAE validation, while Student-$t_{\alpha_i}$ priors regularize training. The pushforward forecast law $q_{\Theta,\mathrm{fut}} := (g_\Theta^{\mathrm{fut}})_\# p_Z$ defines Monte Carlo (MC) and IS targets, whereas $q_{\Theta,K}$ (or calibrated $q_{\Theta,K}^{\mathrm{cal}}$) supplies terminal uncertainty for marginal risk.

Define angle deviations $\Delta\boldsymbol{\delta} := \tilde{\boldsymbol{\delta}} - \boldsymbol{\delta}_{\mathrm{eq}}$ and Kron-reduced susceptances $B_{ij} := \mathrm{Im}(Y_{\mathrm{red},ij})$ ($B_{ij} > 0$ for $i \neq j$). With lossless injections $P^B_i := \sum_j E'_i E'_j B_{ij}\sin\Delta_{\mathrm{eq},ij}$ ($\Delta_{\mathrm{eq},ij} := \delta_{\mathrm{eq},i} - \delta_{\mathrm{eq},j}$), equilibria satisfy $V(\boldsymbol{\delta}_{\mathrm{eq}}, \mathbf{0}) = 0$ and $\nabla V(\boldsymbol{\delta}_{\mathrm{eq}}, \mathbf{0}) = \mathbf{0}$ \cite{chiang1988foundations}. Using the outward-motion indicator $\chi_{\mathrm{out}} := \mathbb{I}\{\Delta\boldsymbol{\delta}^\top\mathbf{M}_d\tilde{\boldsymbol{\omega}} > 0\}$, the lossless energy function and boundary-proximity score are
\begin{equation*}
\begin{aligned}
V(\tilde{\boldsymbol{\delta}}, \tilde{\boldsymbol{\omega}}) &= \frac{\omega_{\mathrm{b}}}{2}\tilde{\boldsymbol{\omega}}^\top\mathbf{M}_d\tilde{\boldsymbol{\omega}} - (\mathbf{P}^B)^\top\Delta\boldsymbol{\delta} \\
&\quad - \sum_{i<j} E'_i E'_j B_{ij}\big(\cos(\tilde{\delta}_i - \tilde{\delta}_j) - \cos\Delta_{\mathrm{eq},ij}\big), \\
\mathcal{B}(\tilde{\boldsymbol{\delta}}, \tilde{\boldsymbol{\omega}}) &= \max\Big\{\max_{i} \frac{|\Delta\delta_i|}{\bar{\delta}_i},\; \frac{V(\tilde{\boldsymbol{\delta}}, \tilde{\boldsymbol{\omega}})}{V_{\mathrm{PEBS},\min}}\,\chi_{\mathrm{out}}\Big\}.
\end{aligned}
\end{equation*}
Here $\bar{\delta}_i := \min(\delta_{\mathrm{crit}}, \delta_{\mathrm{PEBS},i})$ ($\delta_{\mathrm{crit}} = \pi/2$). For each generator $i$, the lower-energy first potential ridge along normalized rays $\pm\mathbf{P}\mathbf{e}_i / (1 - w_{m,i})$ defines barrier $V_{\mathrm{PEBS},i}$ and excursion $\delta_{\mathrm{PEBS},i}$. The system barrier is $V_{\mathrm{PEBS},\min} := \min_i V_{\mathrm{PEBS},i}$. Define first-passage time $\tau_{\mathrm{bdry}} := \Delta t\min\{1 \le k \le K_f \mid \mathcal{B}_{K+k} \ge 1\}$ (with $\min\varnothing := +\infty$) and crossing indicator $Y := \mathbb{I}\{\tau_{\mathrm{bdry}} \le T_f\}$. For initially violating states ($\mathcal{B}_K \ge 1$), $\tau_{\mathrm{bdry}}$ denotes the first forecast exceedance, whereas subsequent crossing probabilities from initially nonviolating states condition on $\mathcal{B}_K < 1$. For any terminal state $\mathbf{x}$, the conditional and posterior-marginal crossing risks are
\begin{equation*}
\begin{aligned}
P_{\mathrm{cross}}(\mathbf{x}) &:= \mathbb{E}_{p_Z}\big[Y \mid \mathbf{x}, \mathbf{h}, \boldsymbol{\delta}_{\mathrm{eq}}\big], \\
P_{\mathrm{marg}}^{(c)} &:= \mathbb{E}_{\mathbf{x}_K \sim q_{\Theta,K}^{(c)}}\big[P_{\mathrm{cross}}(\mathbf{x}_K)\big].
\end{aligned}
\end{equation*}
Here $c = 1$ recovers the uncalibrated posterior $q_{\Theta,K}^{(1)} = q_{\Theta,K}$, whereas $c = c_{\mathrm{cal}}$ yields the spread-calibrated marginal $q_{\Theta,K}^{(c_{\mathrm{cal}})} = q_{\Theta,K}^{\mathrm{cal}}$. We evaluate conditional risk at $\widehat{\mathbf{x}}_K$ and oracle $\mathbf{x}_K^\star$; Section~V-F examines physical loss of synchronism.

\subsection{Defensive Big-Jump Importance Sampling}

\begin{algorithm}[!t]
\caption{Coherent Rank-\{1, 2\} Union Control-Variate IS}
\label{alg:rare_is}
\begin{algorithmic}[1]
\REQUIRE $\widehat{\mathbf{x}}_K$, $\mathbf{h}$, $\boldsymbol{\delta}_{\mathrm{eq}}$, $\bar{\delta}_i$, $V_{\mathrm{PEBS},\min}$, $N_{\mathrm{IS}}$, $\eta = 0.70$, $\tau_1(N_g)$, $\tau_2 = 0.50$.
\STATE Compute $z_{\mathrm{crit},g,k}^\pm$ using stride-four directional swing probes.
\STATE Allocate exact component counts and generate independent stratified blocks $\mathcal{I}_A, \mathcal{I}_B$, retaining nominal antipodal pairs within each block.
\STATE Set $\log w_j = \log p_Z(\mathbf{z}^{(j)}) - \log q_{\mathrm{BJP}}(\mathbf{z}^{(j)})$ with $\bar{\eta}_m$.
\STATE Compute $\mu_{\tau_1,\tau_2}$ from \eqref{eq:union_survival} and evaluate $I_{\Phi}(\mathbf{z}^{(j)})$.
\STATE Roll out each trajectory to obtain $Y_j$ and $\tau_{\mathrm{bdry},j}$.
\STATE Fit within-block ridge vectors $\widehat{\boldsymbol{\beta}}_A, \widehat{\boldsymbol{\beta}}_B$ and cross-apply to the opposite block.
\STATE Return $\widehat{P}_{\mathrm{CV}} = [\widehat{P}_{\mathrm{raw}}]_+$ using \eqref{eq:cv_est}, and \eqref{eq:cond_cdf} whenever $\sum_j w_j Y_j > 0$.
\end{algorithmic}
\end{algorithm}

Algorithm~\ref{alg:rare_is} implements a two-block big-jump proposal (BJP) using a controlling-unstable-equilibrium-point (CUEP)-inspired PEBS heuristic, denoted CUEP BJP-IS \cite{rhee2019sample,owen2000safe,hartmann2024nonasymptotic}. Let $\Delta V_g^\pm$ and $d_g^\pm$ denote remaining energy and angle margins over remaining horizon $T_k := (K_f - k + 1)\Delta t$. The terminal net accelerating power is $P_{\mathrm{acc},g} := P_{m,g} - P_{e,g}(\widehat{\boldsymbol{\delta}}_K) - D_g\tilde{\omega}_{g,K}$. Effective momentum then reads $p_{g,k} := M_g\tilde{\omega}_{g,K} + 0.35(k - 1)\Delta t\,P_{\mathrm{acc},g}$. Writing $[x]_+ := \max\{x, 0\}$, balancing margins with $p_{g,k}$ gives the impulses
\begin{equation*}
\begin{aligned}
u_{\mathrm{E},g,k}^\pm &:= \Big[\sqrt{2 M_g \Delta V_g^\pm / \omega_{\mathrm{b}} + p_{g,k}^2} \mp p_{g,k}\Big]_+, \\
u_{\mathrm{K},g,k}^\pm &:= \Big[M_g d_g^\pm / (\omega_{\mathrm{b}} T_k) \mp p_{g,k}\Big]_+.
\end{aligned}
\end{equation*}
Taking the tighter bound above $u_{\min} := 0.08/\sqrt{\omega_{\mathrm{b}}}$ and standardizing by $\Delta u_{0,g,k}$ and $s_{\mathrm{dir},g,k}^\pm$ gives
\begin{equation*}
\begin{aligned}
u_{g,k}^\pm &:= \max\big\{u_{\min},\, \min(u_{\mathrm{E},g,k}^\pm, u_{\mathrm{K},g,k}^\pm)\big\}, \\
z_{\mathrm{crit},g,k}^\pm &:= \clip\big[(u_{g,k}^\pm \mp \Delta u_{0,g,k})/s_{\mathrm{dir},g,k}^\pm,\, 1.5,\, 500\big].
\end{aligned}
\end{equation*}
These thresholds (computed from $1 + 8N_g$ batched innovation-flow evaluations and zero swing rollouts) parameterize both the proposal and the control event $\Phi_{\tau_1,\tau_2}$ below. Each full COI rollout determines the actual crossing indicator $Y_j$; note that $\mathcal{B} \ge 1$ over $0.16$~s omits transfer conductances $G_{ij}$ and is a short-horizon proxy instead of long-horizon loss of synchronism.

We split $N_{\mathrm{IS}}$ draws into two independent blocks of size $N_{\mathrm{blk}} = N_{\mathrm{IS}}/2$. Each block contains $n_{0,\mathrm{blk}}$ nominal antipodal Latin-hypercube draws, $n_{2,\mathrm{blk}}$ rank-2 draws, and $n_{1,\mathrm{blk}}$ rank-1 draws (exact counts in Appendix~A). Index generator-time coordinates by $d \in \{1, \dots, D_{\mathrm{fut}}\}$, with exact fractions $\bar{\eta}_m := n_{m,\mathrm{blk}} / N_{\mathrm{blk}}$ and likelihood ratios $R_{m,d}(z_d) := q_{m,d}(z_d) / p_0(z_d)$. The defensive mixture density ratio equals
\begin{equation*}
\begin{aligned}
\frac{q_{\mathrm{BJP}}(\mathbf{z})}{p_Z(\mathbf{z})} &= \bar{\eta}_0 + \bar{\eta}_1\sum_{d=1}^{D_{\mathrm{fut}}}\pi_d R_{1,d}(z_d) \\
&\quad + \bar{\eta}_2\sum_{(a,b)}\varpi_{ab} R_{2,a}(z_a)R_{2,b}(z_b).
\end{aligned}
\end{equation*}
Weights $\pi_d$ normalize $(z_{\mathrm{crit},d}^+)^{-\nu_Z} + (z_{\mathrm{crit},d}^-)^{-\nu_Z}$ ($\nu_Z = 1.5$), while $\varpi_{ab}$ favors same-generator top-hazard pairs. Bimodal Student-$t$ components $q_{1,d}, q_{2,d}$ concentrate near thresholds, contracted for rank-2 draws (Appendix~A). Since $q_{\mathrm{BJP}}(\mathbf{z}) \ge \bar{\eta}_0 p_Z(\mathbf{z})$, we have $w_{\mathrm{BJP}}(\mathbf{z}) = p_Z(\mathbf{z}) / q_{\mathrm{BJP}}(\mathbf{z}) \le \bar{\eta}_0^{-1} \le (1-\eta)^{-1}$, bounding the worst-case second moment as $\mathbb{E}_{q_{\mathrm{BJP}}}[w_{\mathrm{BJP}}^2 Y] \le \bar{\eta}_0^{-1} P_{\mathrm{cross}}(\widehat{\mathbf{x}}_K)$ \cite{hesterberg1995weighted,owen2000safe}. At $\eta = 0.70$ with block size $N_{\mathrm{blk}} = 64$, fraction $\bar{\eta}_0 = 20/64$ yields $w_{\mathrm{BJP}} \le 3.20$.

\subsection{Coherent Union Control Variate}

A single-threshold rank-1 trigger misses coherent shocks below $\tau_1$. Set thresholds $\tau_2 = 0.50$ and $\tau_1(N_g) := 0.910 + 0.040\sqrt{\max(0, N_g - 4)/12}$. For direction $s \in \{+1, -1\}$ with $z_{\mathrm{crit},g,k}^{\pm 1} := z_{\mathrm{crit},g,k}^\pm$, define $\xi_{g,k}^s := [s z_{g,k}]_+ / z_{\mathrm{crit},g,k}^s$. One large or two moderate same-sign shocks define (Fig.~\ref{fig:crossing_mech}(b))
\begin{equation*}
\begin{aligned}
\Phi_{\tau_1,\tau_2} &:= \bigcup_{g,s}\big\{\mathbf{z} \mid \max_k \xi_{g,k}^s \ge \tau_1\big\} \\
&\quad \cup \bigcup_{g,s}\Big\{\mathbf{z} \;\Big|\; \sum_{k=1}^{K_f}\mathbb{I}\{\xi_{g,k}^s \ge \tau_2\} \ge 2\Big\}.
\end{aligned}
\end{equation*}
Under symmetric nominal distribution $F_0$, define tail probabilities $F_{g,k}^\pm(\tau) := F_0(-\tau z_{\mathrm{crit},g,k}^\pm)$. Safe-core probabilities $r_{g,k} := 1 - F_{g,k}^+(\tau_2) - F_{g,k}^-(\tau_2)$ yield annular ratios $\rho_{g,k}^\pm := [F_{g,k}^\pm(\tau_2) - F_{g,k}^\pm(\tau_1)] / r_{g,k}$. Summarize each generator by
\begin{equation*}
R_g := \prod_{k=1}^{K_f} r_{g,k}, \quad S_g^\pm := \sum_{k=1}^{K_f} \rho_{g,k}^\pm, \quad \Xi_g := \sum_{k=1}^{K_f} \rho_{g,k}^+ \rho_{g,k}^-.
\end{equation*}
Let $\overline{P}_g$ denote the nominal survival probability of generator $g$. Factorizing across generators yields (Appendix~A)
\begin{equation}\label{eq:union_survival}
\begin{aligned}
\overline{P}_g &= R_g\big[(1 + S_g^+)(1 + S_g^-) - \Xi_g\big], \\
\mu_{\tau_1,\tau_2} &= 1 - \prod_{g=1}^{N_g} \overline{P}_g.
\end{aligned}
\end{equation}
Term $\Xi_g$ excludes same-step opposite-sign excursions, giving the exact union probability in $\mathcal{O}(N_g K_f)$ operations.

Next, set $I_{\Phi}(\mathbf{z}) := \mathbb{I}\{\mathbf{z} \in \Phi_{\tau_1,\tau_2}\}$ and define zero-mean control vectors $\mathbf{c}_j := [w_j I_{\Phi}(\mathbf{z}^{(j)}) - \mu_{\tau_1,\tau_2},\; w_j - 1]^\top$, pairing our coherent-event control with the mixture-component control $(w_j - 1)$ \cite{owen2000safe}. For each block $b \in \{A, B\}$, form block averages $\overline{wY}_b$ and $\bar{\mathbf{c}}_b$ over $\mathcal{I}_b$, and stack the centered controls and weighted indicators $w_j Y_j$ into $\mathbf{C}_b$ and $\mathbf{e}_b$. Solving $\widehat{\boldsymbol{\beta}}_b = (\mathbf{C}_b^\top \mathbf{C}_b + \lambda_b \mathbf{I}_2)^{-1}\mathbf{C}_b^\top \mathbf{e}_b$ with ridge $\lambda_b := \max\{10^{-3},\, 0.15\,\tr(\mathbf{C}_b^\top \mathbf{C}_b) / N_{\mathrm{blk}}\}$ and applying each block's weights to the opposite block keeps estimation unbiased. Self-normalizing gives the conditional hitting-time cumulative distribution function (CDF)
\begin{subequations}\label{eq:cv_and_cdf}
\begin{align}
\widehat{P}_{\mathrm{raw}} &:= \frac{1}{2}\big[(\overline{wY}_A - \widehat{\boldsymbol{\beta}}_B^\top \bar{\mathbf{c}}_A) + (\overline{wY}_B - \widehat{\boldsymbol{\beta}}_A^\top \bar{\mathbf{c}}_B)\big], \label{eq:cv_est} \\
\widehat{F}_{\mathrm{hit}}(t) &:= \frac{\sum_{j=1}^{N_{\mathrm{IS}}} w_j Y_j\,\mathbb{I}\{\tau_{\mathrm{bdry},j} \le t\}}{\sum_{j=1}^{N_{\mathrm{IS}}} w_j Y_j}. \label{eq:cond_cdf}
\end{align}
\end{subequations}
For fixed directional thresholds, exact mixture fractions and independent blocks ensure $\mathbb{E}[\widehat{P}_{\mathrm{raw}}] = P_{\mathrm{cross}}(\widehat{\mathbf{x}}_K)$ conditional on the forecast inputs (Appendix~A). Nonnegative truncation $\widehat{P}_{\mathrm{CV}} := [\widehat{P}_{\mathrm{raw}}]_+$ introduces bias $\mathbb{E}[[-\widehat{P}_{\mathrm{raw}}]_+]$, although no truncation occurred across 600 paired trials (Section~V-F). The self-normalized estimator \eqref{eq:cond_cdf} is separate from control-variate correction and applies whenever $\sum_j w_j Y_j > 0$.

\section{Experimental Results}

% --- Inlined from tab2_benchmarks.tex ---
\begin{table}[!t]
\centering
\scriptsize
\renewcommand{\arraystretch}{0.96}
\setlength{\tabcolsep}{1.5pt}
\caption{Benchmark power grids and disturbance protocols.}
\label{tab:benchmarks}
\begin{tabular*}{\columnwidth}{@{\extracolsep{\fill}}lrrcl@{}}
\toprule
\textbf{Grid} & \multicolumn{1}{c}{$N_b/N_g$} & \multicolumn{1}{c}{\textbf{PMU/Drop}} & \multicolumn{1}{c}{$(\alpha,\gamma,\sigma)$} & \textbf{Protocol} \\
\midrule
Kundur & 11/4 & 2/10\% & $1.40, 0.055, 0.025$ & Source train/test \\
IEEE 39 & 39/10 & 6/12\% & $1.45, 0.055, 0.030$ & $\pm12\%\,M,D$; shift \\
IEEE 68 & 68/16 & 7/10\% & $1.45, 0.055, 0.030$ & Rare-event scaling \\
\addlinespace[1.5pt]
WECC 179 \cite{maslennikov2016test} & 179/29 & 16/12\% & $1.45, 0.055, 0.030$ & $\pm11\%\,M,D$; 0.12\,rad \\
NPCC 140 & 140/48 & 19/12\% & $1.45, 0.055, 0.030$ & Rare-event scaling \\
\bottomrule
\end{tabular*}
\vspace{2pt}\par{\raggedright\scriptsize Kundur uses $48/12/6$ train/test/$N{-}1$ windows; IEEE~39 places $4$ generator and $2$ IBR PMUs. WECC ($263$ lines, $100$~megavolt-ampere base) and NPCC ($233$ lines) are real-grid equivalents \cite{cui2021andes}. All grids add $5\%$ bad data ($8\sigma_{\mathrm{meas}}$, $\sigma_{\mathrm{meas}}=0.008$) and IBR bursts ($\alpha_{\mathrm{IBR}}=\alpha$, scales $0.05/0.025$).\par}
\end{table}
% --- End tab2_benchmarks.tex ---
% --- Inlined from tab2_kundur.tex ---
\begin{table*}[!t]
\centering
\footnotesize
\renewcommand{\arraystretch}{0.80}
\setlength{\aboverulesep}{0.22ex}
\setlength{\belowrulesep}{0.26ex}
\setlength{\tabcolsep}{2.0pt}
\caption{State-estimation RMSE and probabilistic performance on the Kundur 11-bus system ($60$~Hz, $S=256$).}
\label{tab:kundur}
\begin{tabular*}{\textwidth}{@{\extracolsep{\fill}}lccccccccr@{}}
\toprule
 & \multicolumn{3}{c}{\textbf{Point Accuracy (RMSE $\downarrow$)}} & \multicolumn{5}{c}{\textbf{Probabilistic Quality \& Calibration}} & \multicolumn{1}{c}{\textbf{Cost}} \\
\cmidrule(lr){2-4}\cmidrule(lr){5-9}\cmidrule(l){10-10}
\textbf{Method} & \textbf{Obs.\ $\delta$ (rad)} & \textbf{Hid.\ $\delta$ (rad)} & \textbf{Hid.\ $\omega$ (p.u.)} & \textbf{CRPS $\downarrow$} & \textbf{QL99 $\downarrow$} & \textbf{Cov90} & \textbf{Cov99} & \textbf{W90 (rad)} & \textbf{Lat.\ (ms) $\downarrow$} \\
\midrule
MCC-EnKS \cite{chen2017mckf} (exact) & \textbf{0.0100} & \textbf{0.0167} & \textbf{0.0017} & \textbf{0.0084} & \textbf{0.0006} & 0.9327 & 0.9712 & 0.0542 & 43.46 \\
Huber-MHE \cite{rao2003mhe} & 0.0133 & 0.0207 & \underline{0.0017} & 0.0131 & 0.0066 & --- & --- & --- & 575.16 \\
MCC-EnKF \cite{chen2017mckf} & 0.0137 & 0.0219 & 0.0021 & 0.0115 & \underline{0.0007} & \underline{0.9263} & \textbf{0.9872} & 0.0841 & \textbf{26.13} \\
L\'evy-PF (256 pt.) & 0.0179 & 0.0335 & 0.0024 & 0.0199 & 0.0010 & \underline{0.9263} & \textbf{0.9872} & 0.1268 & \underline{29.88} \\
Flow Matching \cite{lin2026pose} & 0.1044 & 0.1104 & 0.0054 & 0.0615 & 0.0033 & 0.8429 & 0.9647 & 0.3253 & 113.22 \\
\midrule
Det.\ PIGNO \cite{le2026pmu_gno} & \underline{0.0112} & 0.0196 & 0.0019 & 0.0117 & 0.0058 & --- & --- & --- & 67.42 \\
Gaussian-Base (ctrl.) & 0.0114 & 0.0195 & 0.0019 & \underline{0.0099} & 0.0012 & \textbf{0.8782} & 0.9327 & 0.0671 & 115.55 \\
\addlinespace[1.5pt]
\textbf{L\'evy-PIGNO (Ours)} & 0.0113 & \underline{0.0195} & 0.0019 & 0.0100 & 0.0015 & 0.9359 & \underline{0.9808} & 0.0925 & 148.99 \\
\bottomrule
\end{tabular*}
\vspace{2pt}\par{\raggedright\scriptsize Obs./Hid.: observed/hidden RMSE; Lat.: latency. MCC-EnKS is an exact-model offline smoother ($0.0996$~rad under IEEE 39-bus mismatch). $S=24$ latency: $91.85$~ms (ours), $73.59$~ms (Gaussian-Base). Calibrated Cov90/Cov99: $0.9583/0.9840$ vs.\ $0.9455/0.9647$.\par}
\end{table*}
% --- End tab2_kundur.tex ---
% --- Inlined from tab3_ieee39.tex ---
\begin{table*}[!t]
\centering
\footnotesize
\renewcommand{\arraystretch}{0.81}
\setlength{\aboverulesep}{0.25ex}
\setlength{\belowrulesep}{0.28ex}
\setlength{\tabcolsep}{2.0pt}
\caption{Cross-grid state-estimation RMSE and probabilistic transfer on IEEE 39-bus and WECC 179-bus ($60$~Hz, $S=256$).}
\label{tab:ieee39}
\begin{tabular*}{\textwidth}{@{\extracolsep{\fill}}lccccccccr@{}}
\toprule
 & \multicolumn{3}{c}{\textbf{Point Accuracy (RMSE $\downarrow$)}} & \multicolumn{5}{c}{\textbf{Probabilistic Quality \& Calibration}} & \multicolumn{1}{c}{\textbf{Cost}} \\
\cmidrule(lr){2-4}\cmidrule(lr){5-9}\cmidrule(l){10-10}
\textbf{Method} & \textbf{Obs.\ $\delta$ (rad)} & \textbf{Hid.\ $\delta$ (rad)} & \textbf{Hid.\ $\omega$ (p.u.)} & \textbf{CRPS $\downarrow$} & \textbf{QL99 $\downarrow$} & \textbf{Cov90} & \textbf{Cov99} & \textbf{W90 (rad)} & \textbf{Lat.\ (ms) $\downarrow$} \\
\midrule
\multicolumn{10}{@{}l}{\textbf{Panel A:} \textit{IEEE 39-bus synthetic benchmark ($10$ machines, $15.4\%$ PMU bus coverage, $60\%$ unmetered generators)}} \\
\addlinespace[1.0pt]
\hspace{0.5em}Huber-MHE \cite{rao2003mhe} & 0.0142 & 0.1009 & 0.0046 & 0.0734 & 0.0367 & --- & --- & --- & 865.69 \\
\hspace{0.5em}MCC-EnKF \cite{chen2017mckf} & 0.0249 & 0.1157 & 0.0030 & 0.0619 & 0.0051 & 0.7788 & 0.9199 & 0.2465 & \underline{47.83} \\
\hspace{0.5em}L\'evy-PF (256 pt.) & 0.1241 & 0.3398 & 0.0080 & 0.2271 & 0.0916 & 0.1042 & 0.1851 & 0.0811 & \textbf{44.45} \\
\hspace{0.5em}Flow Matching \cite{lin2026pose} & 0.2470 & 0.3321 & 0.0063 & 0.2339 & 0.0406 & 0.2837 & 0.5136 & 0.3895 & 251.53 \\
\cmidrule{1-10}
\hspace{0.5em}L\'evy-PIGNO (Frozen + Cal.) & \textbf{0.0074} & \textbf{0.0715} & \textbf{0.0021} & \textbf{0.0402} & \textbf{0.0028} & \underline{0.8862} & \underline{0.9832} & 0.2809 & 180.01 \\
\hspace{0.5em}\textbf{L\'evy-PIGNO (Adapted)} & \underline{0.0076} & \underline{0.0769} & \underline{0.0022} & \underline{0.0438} & \underline{0.0031} & \textbf{0.9062} & \textbf{0.9872} & 0.3271 & 161.68 \\
\midrule
\addlinespace[1.0pt]
\multicolumn{10}{@{}l}{\textbf{Panel B:} \textit{WECC 179-bus ($29$ machines, $8.9\%$ PMU bus coverage, $58.6\%$ unmetered generators)}} \\
\addlinespace[1.0pt]
\hspace{0.5em}Huber-MHE \cite{rao2003mhe} & \underline{0.0111} & \textbf{0.1060} & 0.0056 & 0.0681 & 0.0341 & --- & --- & --- & 991.59 \\
\hspace{0.5em}MCC-EnKF \cite{chen2017mckf} & 0.0186 & 0.1302 & 0.0024 & 0.0685 & 0.0079 & 0.6680 & 0.8416 & 0.2087 & \textbf{74.16} \\
\hspace{0.5em}L\'evy-PF (256 pt.) & 0.1468 & 0.1922 & 0.0034 & 0.1453 & 0.0613 & 0.0837 & 0.1284 & 0.0452 & \underline{77.29} \\
\hspace{0.5em}Flow Matching \cite{lin2026pose} & 0.1219 & 0.1665 & 0.0057 & 0.0938 & \textbf{0.0062} & 0.7769 & \textbf{0.9378} & 0.4001 & 961.61 \\
\cmidrule{1-10}
\hspace{0.5em}L\'evy-PIGNO (Frozen + Cal.) & 0.0132 & 0.1108 & \underline{0.0019} & \underline{0.0570} & \underline{0.0065} & \textbf{0.7870} & \underline{0.8730} & 0.3034 & 450.07 \\
\hspace{0.5em}\textbf{L\'evy-PIGNO (Adapted)} & \textbf{0.0086} & \underline{0.1063} & \textbf{0.0018} & \textbf{0.0517} & 0.0066 & \underline{0.7842} & 0.8691 & 0.2541 & 369.67 \\
\bottomrule
\end{tabular*}
\vspace{2pt}\par{\raggedright\scriptsize $S=24$ latencies (frozen/adapted): $117.30/91.52$~ms (IEEE 39-bus), $216.97/204.45$~ms (WECC 179-bus). Both Frozen + Cal.\ and Adapted apply \eqref{eq:conformal} on disjoint target windows. Calibrated-grid MCC-EnKF/Huber-MHE obtain $0.0988/0.0992$~rad hid.\ $\delta$ RMSE ($0.0526/0.0739$ CRPS) on IEEE 39-bus and $0.1171/0.1069$~rad ($0.0583/0.0675$ CRPS) on WECC 179-bus.\par}
\end{table*}
% --- End tab3_ieee39.tex ---
% --- Inlined from tab4_rare_event.tex ---
﻿\begin{table*}[!t]
\centering
\footnotesize
\renewcommand{\arraystretch}{0.81}
\setlength{\aboverulesep}{0.22ex}
\setlength{\belowrulesep}{0.26ex}
\setlength{\tabcolsep}{1.1pt}
\caption{Boundary-crossing probability, cost-normalized relative efficiency (RE), and first-passage-time estimation ($N_{\mathrm{IS}} = 128$).}
\label{tab:rare_event}
\begin{tabular*}{\textwidth}{@{\extracolsep{\fill}}lcccrrc@{\hspace{12pt}}cccrrc@{}}
\toprule
\textbf{Method} & \shortstack{\textbf{Mean}\\\textbf{$\widehat{P}$}} & \shortstack{\textbf{Rel.}\\\textbf{RMSE $\downarrow$}} & \shortstack{\textbf{RE}\\\textbf{$\uparrow$}} & \multicolumn{1}{c}{\shortstack{\textbf{ESS}\\\textbf{$\uparrow$}}} & \multicolumn{1}{c}{\shortstack{\textbf{$\max w$}\\\textbf{$\downarrow$}}} & \shortstack{\textbf{$W_1$}\\\textbf{(s) $\downarrow$}} & \shortstack{\textbf{Mean}\\\textbf{$\widehat{P}$}} & \shortstack{\textbf{Rel.}\\\textbf{RMSE $\downarrow$}} & \shortstack{\textbf{RE}\\\textbf{$\uparrow$}} & \multicolumn{1}{c}{\shortstack{\textbf{ESS}\\\textbf{$\uparrow$}}} & \multicolumn{1}{c}{\shortstack{\textbf{$\max w$}\\\textbf{$\downarrow$}}} & \shortstack{\textbf{$W_1$}\\\textbf{(s) $\downarrow$}} \\
\midrule
 & \multicolumn{6}{c}{\textbf{Kundur} ($32$, $0.0324$, $0.0987$~s)} & \multicolumn{6}{c@{}}{\textbf{IEEE 39-bus} ($80$, $0.0505$, $0.0969$~s)} \\
\cmidrule(r){2-7}\cmidrule(l){8-13}
Naive MC & 0.0340 & 0.4856 & 1.0 & 128.00 & 1.00 & 0.0228 & 0.0426 & 0.4086 & 1.0 & 128.00 & 1.00 & 0.0217 \\
Full-Space IS & 0.0222 & 0.6470 & 0.19 & 8.64 & 177.99 & 0.0271 & 0.0146 & 0.8771 & 0.10 & 3.31 & 203.59 & 0.0322 \\
Fixed-Subspace IS & 0.0333 & 0.4638 & 0.41 & 53.36 & 10.80 & 0.0281 & 0.0360 & 0.5036 & 0.32 & 53.84 & 9.91 & 0.0278 \\
Defensive CEM-IS \cite{uribe2021cross} & 0.0321 & 1.4422 & 0.03 & 13.50 & 4.92 & 0.0391 & 0.0460 & 1.3071 & 0.06 & 13.24 & 4.92 & 0.0421 \\
Subset Simulation \cite{au2001subset} & 0.0324 & 0.6223 & 0.14 & \multicolumn{1}{c}{---} & 1.00 & 0.0336 & 0.0453 & 0.5036 & 0.20 & \multicolumn{1}{c}{---} & 1.00 & 0.0295 \\
\cmidrule(r){1-7}\cmidrule(l){8-13}
\textbf{CUEP BJP-IS (Ours)} & 0.0335 & \textbf{0.0955} & \textbf{13.6} & 52.57 & 3.15 & \textbf{0.0066} & 0.0492 & \textbf{0.0810} & \textbf{13.4} & 55.36 & 3.14 & \textbf{0.0064} \\
\midrule
\addlinespace[1.2pt]
 & \multicolumn{6}{c}{\textbf{IEEE 68-bus} ($128$, $0.0846$, $0.0960$~s)} & \multicolumn{6}{c@{}}{\textbf{WECC 179-bus} ($232$, $0.0385$, $0.0930$~s)} \\
\cmidrule(r){2-7}\cmidrule(l){8-13}
Naive MC & 0.0859 & 0.2092 & 1.0 & 128.00 & 1.00 & 0.0147 & 0.0375 & 0.3556 & 1.0 & 128.00 & 1.00 & 0.0211 \\
Full-Space IS & 0.0054 & 0.9452 & 0.03 & 2.88 & 41.22 & 0.0312 & 0.0003 & 0.9927 & 0.08 & 1.97 & 2.42 & 0.0417 \\
Fixed-Subspace IS & 0.0947 & 0.4278 & 0.14 & 52.46 & 9.80 & 0.0220 & 0.0403 & 0.6110 & 0.19 & 49.85 & 10.85 & 0.0264 \\
Defensive CEM-IS \cite{uribe2021cross} & 0.0879 & 0.8587 & 0.04 & 13.26 & 4.92 & 0.0427 & 0.0308 & 1.1808 & 0.05 & 13.15 & 4.92 & 0.0475 \\
Subset Simulation \cite{au2001subset} & 0.0766 & 0.3439 & 0.13 & \multicolumn{1}{c}{---} & 1.00 & 0.0234 & 0.0338 & 0.5496 & 0.16 & \multicolumn{1}{c}{---} & 1.00 & 0.0373 \\
\cmidrule(r){1-7}\cmidrule(l){8-13}
\textbf{CUEP BJP-IS (Ours)} & 0.0825 & \textbf{0.0528} & \textbf{8.2} & 59.62 & 3.10 & \textbf{0.0063} & 0.0386 & \textbf{0.0912} & \textbf{5.9} & 52.26 & 3.16 & \textbf{0.0074} \\
\midrule
\addlinespace[1.2pt]
 & \multicolumn{6}{c}{\textbf{NPCC 140-bus} ($384$, $0.0692$, $0.0956$~s)} & \multicolumn{6}{c@{}}{\textbf{Kundur Rare} ($32$, $1.28{\times}10^{-3}$, $0.0946$~s)} \\
\cmidrule(r){2-7}\cmidrule(l){8-13}
Naive MC & 0.0746 & 0.3300 & 1.0 & 128.00 & 1.00 & 0.0179 & 0.00156 & 2.4514 & 1.0 & 128.00 & 1.00 & 0.0510 \\
Full-Space IS & $<10^{-6}$ & 1.0000 & 0.07 & 1.47 & $<10^{-3}$ & 0.0414 & \multicolumn{1}{c}{---} & \multicolumn{1}{c}{---} & \multicolumn{1}{c}{---} & \multicolumn{1}{c}{---} & \multicolumn{1}{c}{---} & \multicolumn{1}{c}{---} \\
Fixed-Subspace IS & 0.0703 & 0.5499 & 0.25 & 50.25 & 10.52 & 0.0247 & 0.00080 & 2.1575 & 0.58 & 52.92 & 10.80 & 0.0468 \\
Defensive CEM-IS \cite{uribe2021cross} & 0.0687 & 0.9093 & 0.11 & 13.08 & 4.92 & 0.0490 & $<10^{-5}$ & 0.9965 & 3.36 & 13.42 & 4.92 & 0.0431 \\
Subset Simulation \cite{au2001subset} & 0.0734 & 0.4625 & 0.26 & \multicolumn{1}{c}{---} & 1.00 & 0.0211 & 0.00195 & 4.0712 & 0.09 & \multicolumn{1}{c}{---} & 1.00 & 0.0452 \\
\cmidrule(r){1-7}\cmidrule(l){8-13}
\textbf{CUEP BJP-IS (Ours)} & 0.0708 & \textbf{0.0745} & \textbf{6.0} & 64.75 & 3.08 & \textbf{0.0080} & 0.00130 & \textbf{0.1035} & \textbf{294.9} & 43.80 & 3.19 & \textbf{0.0083} \\
\bottomrule
\end{tabular*}
\vspace{2pt}\par{\raggedright\scriptsize Parentheses: $(D_{\mathrm{fut}}, P_{\mathrm{ref}}, \bar{\tau}_{\mathrm{ref}})$. Equal-rollout $\mathrm{RE} := (T_{\mathrm{MC}}\mathrm{MSE}_{\mathrm{MC}})/(T\mathrm{MSE})$ vs.\ Naive MC ($N_{\mathrm{IS}}{=}128$, incl.\ probes). Nominal: 20 trials ($100\text{k}$--$120\text{k}$ ref.). Kundur Rare ($400\text{k}$ ref., 40 trials): $40/40$ hits, hit-ESS $20.21$; Xeon matched-time MC ($512$): $1.1245$ vs.\ $0.1240$. At $3.96{\times}10^{-4}$ ($1\text{M}$ ref.): Ours $0.2993$ (RE $158.0$) vs.\ $5.2184$. IEEE~39 Rare ($1.47{\times}10^{-3}$, $400\text{k}$ ref., 40 trials): Ours $0.1121$ (RE $108.8$, $40/40$, $W_1{=}0.0151$~s) vs.\ $1.5235$ MC ($128$); Xeon MC ($384$): $1.2659$ vs.\ $0.1464$.\par}
\end{table*}
% --- End tab4_rare_event.tex ---
% --- Inlined from tab5_ablations.tex ---
﻿\begin{table*}[!t]
\centering
\footnotesize
\renewcommand{\arraystretch}{0.81}
\setlength{\aboverulesep}{0.24ex}
\setlength{\belowrulesep}{0.28ex}
\setlength{\tabcolsep}{1.6pt}
\caption{Controlled component ablations, 200-trial paired control-variate analysis, and physical DAE validation.}
\label{tab:ablations}
\begin{tabular*}{\textwidth}{@{\extracolsep{\fill}}llcccccc@{}}
\toprule
\multicolumn{8}{@{}l}{\textbf{Panel A:} \textit{IEEE 39-bus RMSE and probabilistic ablations (seed 42, $60$~Hz, $S=256$, uncalibrated)}} \\
\midrule
\textbf{Regime} & \textbf{Configuration} & \textbf{Obs.\ $\delta$ (rad) $\downarrow$} & \textbf{Hid.\ $\delta$ (rad) $\downarrow$} & \textbf{Hid.\ $\omega$ (p.u.) $\downarrow$} & \textbf{CRPS $\downarrow$} & \textbf{W90 (rad)} & \textbf{Cov90 / Cov99} \\
\midrule
\textit{Frozen} & No self-cal., slope 9.0 & 0.0075 & 0.0740 & 0.0021 & 0.0399 & 0.1302 & 0.7043 / 0.9127 \\
 & \textbf{Full frozen (cap 13.5, slope 22.0)} & 0.0074 & 0.0715 & 0.0021 & 0.0389 & 0.2020 & 0.8061 / 0.9639 \\
\cmidrule{1-8}
\textit{Adapted} & No de-inj., slope 9.0 & 0.0076 & 0.0766 & 0.0022 & 0.0416 & 0.1319 & 0.6891 / 0.9054 \\
 & \textbf{Full adapted (cap 13.5, slope 22.0)} & 0.0076 & 0.0769 & 0.0022 & 0.0416 & 0.2032 & 0.7869 / 0.9527 \\
\end{tabular*}
\vspace{1.5pt}
\begin{tabular*}{\textwidth}{@{\extracolsep{\fill}}lccc@{}}
\midrule
\multicolumn{4}{@{}l}{\textbf{Panel B:} \textit{Paired control-variate ablation in rare-event IS ($N_{\mathrm{IS}} = 128$, $2\times 64$ blocks, 200 paired trials vs.\ 120k MC)}} \\
\midrule
\textbf{Control-Variate Variant} & \textbf{Kundur Rel.\ RMSE (95\% CI)} & \textbf{IEEE 39-bus Rel.\ RMSE (95\% CI)} & \textbf{IEEE 68-bus Rel.\ RMSE (95\% CI)} \\
\midrule
No control variate ($2\times 64$ blocks) & 0.1227 [0.110, 0.136] & 0.1123 [0.102, 0.122] & 0.0968 [0.087, 0.106] \\
Weight-only $(w - 1)$ variate & 0.1160 [0.104, 0.128] & 0.1055 [0.095, 0.115] & 0.0840 [0.076, 0.091] \\
Rank-1 union variate (matched $\tau_1$) & \textbf{0.1124} [0.101, 0.123] & \underline{0.0877} [0.079, 0.096] & \textbf{0.0673} [0.061, 0.073] \\
\cmidrule{1-4}
\textbf{Coherent Rank-\{1, 2\} (Ours)} & \underline{0.1126} [0.101, 0.124] & \textbf{0.0869} [0.079, 0.095] & \underline{0.0674} [0.061, 0.073] \\
\end{tabular*}
\vspace{1.5pt}
\begin{tabular*}{\textwidth}{@{\extracolsep{\fill}}lcccccc@{}}
\midrule
\multicolumn{7}{@{}l}{\textbf{Panel C:} \textit{Causal sparse-PMU LoS triage ($300$ stressed runs, seed~1777) and held-out boundary-crossing decomposition}} \\
\midrule
 & \multicolumn{3}{c}{\textbf{Causal Sparse-PMU Triage}} & \multicolumn{3}{c}{\textbf{Held-Out Boundary Crossing}} \\
\cmidrule(lr){2-4}\cmidrule(l){5-7}
\textbf{Grid} & \textbf{AUROC (Marg.\ / $V_0$)} & \textbf{Selected @80\%} & \textbf{Net Lead $>0$} & \textbf{Cond.\ ($\widehat{\mathbf{x}}_K / \mathbf{x}_K^\star$)} & \textbf{Marg.\ (Raw / Cal.)} & \textbf{$P_{\mathrm{DAE}}^{\mathrm{true}} / P_{\mathrm{DAE}}^{\mathrm{model}}$} \\
\midrule
Kundur (16 win.) & 0.845 / 0.806 & 0.643 & 31.1\% & 0.0335 / 0.0354 & 0.0497 / 0.0521 & 0.0194 / 0.0402 \\
IEEE 39 (16 win.) & 0.675 / 0.693 & 0.653 & 84.4\% & 0.1107 / 0.1119 & 0.1497 / 0.2455 & 0.0835 / 0.1090 \\
WECC 179 (1 win.$^\dagger$) & --- & --- & --- & 0.0281 / 0.0172 & 0.6878 / 0.8118 & 0.0070 / 0.0210 \\
\bottomrule
\end{tabular*}
\vspace{2pt}\par{\raggedright\scriptsize Panel~A: eq.\ error $0.2820{\to}0.0173$~rad ($-93.9\%$). Panel~B: $0/600$ trunc.; paired percentile bootstrap ($2{,}000$ resamples, squared-error diff.); Rank-1 vs.\ no-CV cuts MSE $16.1\%$/$39.0\%$/$51.6\%$ ($p{\le}0.001$); Rank-\{1,2\} vs.\ Rank-1 cuts MSE $1.9\%$ on IEEE~39 ($p{=}0.003$). Panel~C: causal $P_{\mathrm{marg}}$ vs.\ $V_0$ AUROC; Net Lead $>0$ at $80\%$ recall after Xeon end-to-end latency ($115.2/190.0$~ms); 16-win.\ CRN means ($c_{\mathrm{cal}}{=}1.27/1.61$, $P_{\mathrm{DAE}}^{\mathrm{id}}{=}0.0240/0.0992$, $4{,}800$ runs/grid). $^\dagger$1-win.\ WECC ($c_{\mathrm{cal}}{=}1.12$, $P_{\mathrm{DAE}}^{\mathrm{id}}{=}0.0100$; outward-gated $P_{\mathrm{init}}{=}81\%/88\%$, $P_{\mathrm{enter}}{=}7\%/10\%$).\par}
\end{table*}
% --- End tab5_ablations.tex ---

\subsection{Experimental Setup and Baselines}

Table~\ref{tab:benchmarks} lists the five grids, including the Western Electricity Coordinating Council (WECC) 179-bus \cite{maslennikov2016test} and Northeast Power Coordinating Council 140-bus equivalents \cite{cui2021andes}, disturbances, and mismatches. We train L\'evy-PIGNO on Kundur for 40 unsupervised steps (seed~42, $K = 12, K_f = 8$, width 36, 4 heads, 3 graph and 4 coupling layers, Chebyshev order~2, $w_Q^{\mathrm{anc}} = 0.15$). Spread calibration uses 24 unlabeled target windows (Kundur uses 24 training windows, $c_{\mathrm{cal}} = 1.27$); risk propagation uses separate 16-window held-out sets on Kundur and IEEE 39-bus, plus one WECC 179-bus window. Adaptation updates mismatch, disturbance, and translation heads over 12 steps while freezing attention and flows. Only WECC 179-bus scales anchor weights by $r_K^{-2}$ ($r_K = 19.11$, zero deadzone on $[-0.75, 1.30]$~rad). DAE checks report oracle-state crossings under true ($P_{\mathrm{DAE}}^{\mathrm{true}}$), identified ($P_{\mathrm{DAE}}^{\mathrm{id}}$), and model-innovation ($P_{\mathrm{DAE}}^{\mathrm{model}}$) laws. Code: \repourl.

Accuracy uses root mean square error (RMSE) and continuous ranked probability score (CRPS) \cite{gneiting2007strictly} ($S = 256$), $0.01/0.99$ quantile loss (QL99), $90\%$ width (W90), and coverage (Cov90/Cov99). Tables bold best and underline second-best entries. Primary timings use a six-core Ryzen 5 5500U CPU; independent interleaved Intel Xeon (2.20~GHz) runs measure matched-time sampling and end-to-end screening latency. Net lead subtracts measured end-to-end latency from the time between the last PMU sample and physical loss of synchronism. Baselines span Huber moving horizon estimation (MHE) \cite{rao2003mhe}, maximum correntropy criterion (MCC) ensemble Kalman filtering (MCC-EnKF) \cite{chen2017mckf} and smoothing (MCC-EnKS), L\'evy particle filtering, Flow Matching \cite{lin2026pose}, deterministic PIGNO \cite{le2026pmu_gno}, and Gaussian-Base ($\pi = 0$).

Rare-event runs compare CUEP BJP-IS against naive MC, antipodal Latin-hypercube (LHS) MC, full-space and fixed-subspace IS, subset simulation \cite{au2001subset}, and defensive cross-entropy IS \cite{uribe2021cross} ($N_{\mathrm{IS}} = 128$). Controlled rarity sweeps lower the forecast innovation log-scale at fixed operating point and boundary. Metrics report $\overline{\widehat{P}}$, equal-rollout efficiency $\mathrm{RE} := (T_{\mathrm{MC}}\mathrm{MSE}_{\mathrm{MC}})/(T\mathrm{MSE})$ (incl.\ probes, distinct from matched-time MC) using mean squared error (MSE), $\max w$, effective sample size, and conditional $W_1$ over hits.

\subsection{Kundur Estimation and Contingency Transfer}

\begin{figure}[!t]
\centering
\includegraphics[width=0.96\columnwidth]{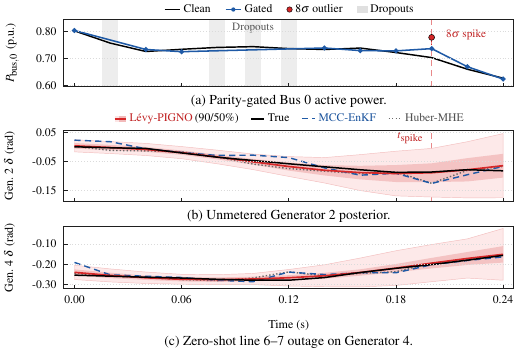}
\caption{Kundur tracking and gating: (a) parity-gated Bus~0 power, (b) unmetered Generator~2 posterior, and (c) Generator~4 under line 6--7 outage.}
\label{fig:kundur}
\end{figure}

On Kundur, all PIGNO variants match in hidden-angle RMSE and beat Huber-MHE and MCC-EnKF (Table~\ref{tab:kundur}). Seeds 42--44 show heavy tails affect dispersion, not point accuracy; calibrated Gaussian-Base needs wider dilation ($1.60$ vs.\ $1.27$) and undercovers $99\%$ ($0.9647$ vs.\ $0.9840$). Exact-model MCC-EnKS leads on Kundur but degrades under mismatch ($0.0996$~rad). Figure~\ref{fig:kundur} shows gating, tracking, and outage transfer ($0.0118 \pm 0.0008$~rad).

\subsection{IEEE 39-Bus and WECC 179-Bus Transfer}

\begin{figure}[!t]
\centering
\includegraphics[width=0.96\columnwidth]{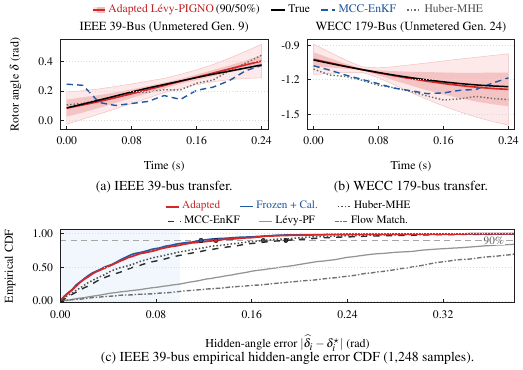}
\caption{Cross-grid reconstruction with adapted L\'evy-PIGNO on (a) IEEE 39-bus and (b) WECC 179-bus, and (c) empirical CDF of absolute hidden-angle errors.}
\label{fig:ieee39}
\end{figure}

On IEEE 39-bus (Table~\ref{tab:ieee39}, Panel~A; Fig.~\ref{fig:ieee39}), the calibrated frozen-weight model achieves the lowest hidden-angle RMSE and CRPS. Over 16 windows, adapted L\'evy-PIGNO averages $0.0734 \pm 0.0059$~rad (standard error) vs.\ $0.0971 \pm 0.0071$ (Huber-MHE) and $0.1122 \pm 0.0074$ (MCC-EnKF). A matched calibration ablation shows Gaussian-Base needs wider dilation ($1.89$ vs.\ $1.61$) and undercovers $99\%$ ($0.9639$ vs.\ $0.9952$). Both variants beat recalibrated MCC-EnKF across three masks ($0.0831, 0.0847$ vs.\ $0.0941$~rad) and MCC-EnKS ($0.0996$~rad).

Recalibration \eqref{eq:calib_obj} cuts hidden equilibrium error 93.9\% with or without de-injection; \eqref{eq:conformal} expands adapted draws ($c_{\mathrm{cal}} = 1.61$ vs.\ $1.40$ frozen, CRPS penalty $\le 5.3\%$). Bus angle RMSE drops 53\% vs.\ MCC-EnKF via \eqref{eq:kcl_dae}. On WECC 179-bus (Panel~B; Fig.~\ref{fig:ieee39}(b)), equilibrium error drops 22.4\%, nearly matching Huber-MHE with lowest CRPS despite undercoverage.

\subsection{Jump-Index Sensitivity and Finite-Window Recovery}

\begin{figure}[!t]
\centering
\includegraphics[width=0.98\columnwidth]{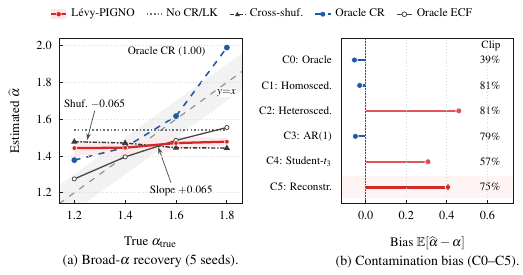}
\caption{Broad-$\alpha$ recovery and contamination audit: (a) five-seed Kundur recovery against controls, and (b) finite-window bias and clipping rates under C0--C5 errors.}
\label{fig:levy_id}
\end{figure}

The narrow range of \eqref{eq:cross_ratio} ($[2.667, 3.039]$) makes finite-window inversion sensitive. In the five-seed Kundur sweep (Fig.~\ref{fig:levy_id}(a)), $\widehat{\alpha}$ responds weakly (slope $0.065$, mean absolute error (MAE) $0.185$). Removing the regularizer yields nearly constant estimates, shuffling reverses the slope ($-0.065$), and adaptation stays flat. Oracle inversion stays noisy (MAE $0.230$); ECF regression \cite{koutrouvelis1980regression} achieves MAE $0.133$.

In the 100-trial audit ($m = 576$, Fig.~\ref{fig:levy_id}(b)), clipping attenuates oracle inversion, while heteroscedastic errors yield positive bias ($+0.459$, 80.5\% clipping) resembling reconstructed innovations ($+0.406$, 75.0\% clipping). Masking IBR PMUs hurts IEEE 39-bus RMSE ($0.0857$~rad) without shifting $\widehat{\alpha}$, consistent with \eqref{eq:cross_ratio} mainly regularizing short windows.

\subsection{Rare-Event Estimation Across Grids}

\begin{figure}[!t]
\centering
\includegraphics[width=0.98\columnwidth]{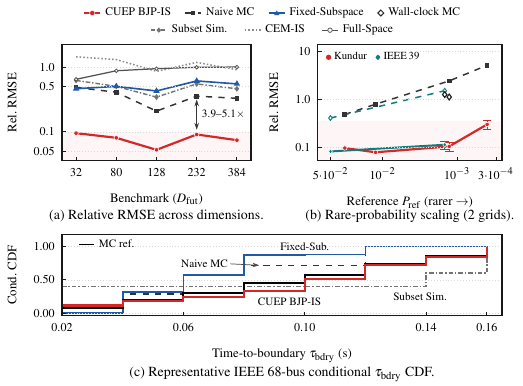}
\caption{Rare-event assessment: (a) relative RMSE across grids, (b) rare-probability scaling (open diamonds: Xeon matched-time MC), and (c) IEEE 68-bus $\tau_{\mathrm{bdry}}$ CDF.}
\label{fig:rare_event}
\end{figure}

At $N_{\mathrm{IS}} = 128$ (Table~\ref{tab:rare_event}, Fig.~\ref{fig:rare_event}(a)), CUEP BJP-IS achieves the lowest Rel.\ RMSE on all five nominal grids within the weight bound. Including $1 + 8N_g$ probes (32\%--65\% runtime), equal-rollout $\mathrm{RE}$ reaches $5.9\times$--$13.6\times$ (baselines $<0.42\times$). In rarer regimes (Fig.~\ref{fig:rare_event}(b)), it records 40/40 crossings ($\max w \le 3.19$) down to $3.96{\times}10^{-4}$ ($\mathrm{RE}$ to $294.9\times$). On Xeon ($1.8\times$ vs.\ Naive MC), it cuts RMSE ninefold vs.\ matched-time MC ($0.1240$ vs.\ $1.1245$, 512 Kundur; $0.1464$ vs.\ $1.2659$, 384 IEEE 39-bus). Conditional $W_1$ improves across grids (Fig.~\ref{fig:rare_event}(c)).

\subsection{Component Ablations and Physical Screening Validation}

\begin{figure}[!t]
\centering
\includegraphics[width=0.98\columnwidth]{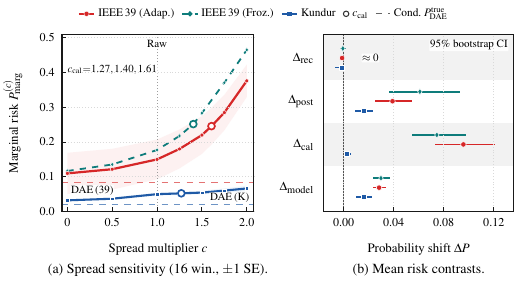}
\caption{Uncertainty propagation on Kundur and IEEE 39-bus (16 windows each): (a) $P_{\mathrm{marg}}^{(c)}$ vs.\ spread multiplier, and (b) mean risk contrasts ($95\%$ CI).}
\label{fig:uncertainty_prop}
\end{figure}

\begin{figure}[!t]
\centering
\includegraphics[width=0.98\columnwidth]{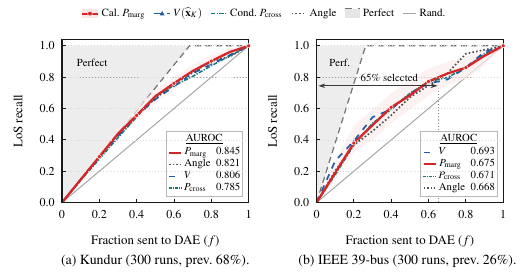}
\caption{Causal sparse-PMU loss-of-synchronism recall curves ($300$ runs, seed~1777; Perfect uses realized labels): (a) Kundur and (b) IEEE 39-bus ($95\%$ bootstrap bands).}
\label{fig:screening_triage}
\end{figure}

Table~\ref{tab:ablations} Panel~A shows self-calibration and tempering gains; capping and de-injection are neutral on IEEE 39-bus. Over 200 paired trials (Panel~B, 0/600 truncations, recall 85.5\%--96.3\%), CIs resample trials and tests use a paired percentile bootstrap on squared-error differences (2{,}000 resamples). Rank-1 control variate (CV) cuts MSE 16.1\%--51.6\% vs.\ no-CV ($p \le 0.001$) and 6.1\%--35.7\% vs.\ $(w - 1)$ ($p \le 0.011$); Rank-2 yields a modest IEEE 39-bus gain (negligible elsewhere).

With $P_{\mathrm{est}} := P_{\mathrm{cross}}(\widehat{\mathbf{x}}_K)$ and $P_\star := P_{\mathrm{cross}}(\mathbf{x}_K^\star)$, these contrasts telescope from oracle DAE risk to calibrated marginal risk (Panel~C, Fig.~\ref{fig:uncertainty_prop}).
\begin{equation*}
\begin{aligned}
\Delta_{\mathrm{rec}} &:= P_{\mathrm{est}} - P_\star, & \Delta_{\mathrm{post}} &:= P_{\mathrm{marg}}^{(1)} - P_{\mathrm{est}}, \\
\Delta_{\mathrm{cal}} &:= P_{\mathrm{marg}}^{(c_{\mathrm{cal}})} - P_{\mathrm{marg}}^{(1)}, & \Delta_{\mathrm{model}} &:= P_\star - P_{\mathrm{DAE}}^{\mathrm{true}}.
\end{aligned}
\end{equation*}
Removing $\mathcal{L}_{\mathrm{LK}}$ inflates oracle risk (0.1782 Kundur, 0.2562 IEEE 39-bus); Gaussian-Base yields zero crossings in 50{,}000 rollouts. Over 16 windows, $\Delta_{\mathrm{rec}}$ stays near zero while $\Delta_{\mathrm{post}}$, IEEE 39-bus $\Delta_{\mathrm{cal}}$, and $\Delta_{\mathrm{model}}$ dominate (the frozen model behaves similarly), without sign cancellation ($\mathrm{MAE}_{\mathrm{rec}}^{P} = 0.0023$--$0.0037$). On the single WECC window, outward-gated $P_{\mathrm{init}}$ ($81.3\%/87.5\%$ energy vs.\ $3.1\%$ angle) accounts for much of the increase ($0.0281 \to 0.6878/0.8118$), while crossing conditional on $\mathcal{B}_K < 1$ stays $6.8\%/10.2\%$. Calibration keeps $0\%$ IEEE 39-bus angle violations yet lifts energy violations $7.2\%\to 23.2\%$ ($1.8\%\to 2.2\%$ Kundur).

In causal triage (seed~1777, 300 loss-of-synchronism (LoS) runs, $\max_{i,j}|\delta_i-\delta_j| > \pi$ in 1.20~s, Panel~C, Fig.~\ref{fig:screening_triage}), calibrated $P_{\mathrm{marg}}$ leads Kundur (area under the receiver operating characteristic curve (AUROC) 0.845, $[0.800, 0.884]$), above rollout (0.828), angle (0.821), energy (0.806), and $P_{\mathrm{cross}}$ (0.785). On IEEE 39-bus, energy (0.693) slightly exceeds $P_{\mathrm{marg}}$ (0.675; 65.3\% selected at 80\% recall). Marginal screening averages 32 direct rollouts over each of 16 posterior draws (Xeon: 115.2~ms Kundur, 190.0~ms IEEE 39-bus). At 80\% recall, Kundur's faster onset gives negative median net lead ($-0.095$~s; 31.1\% positive), whereas IEEE 39-bus retains positive lead on 84.4\% (median 0.310~s). Seed~777 gives AUROC 0.891/0.704 (vs.\ 0.878/0.683 for $V_0$).

\section{Discussion and Operational Scope}

State reconstruction, interval calibration, and risk estimation impose distinct requirements. On IEEE 39-bus, spread correction improves coverage while lifting marginal risk; assessing risk calibration requires separate physical validation. Adaptation trades accuracy for coverage on IEEE 39-bus yet improves WECC RMSE and CRPS. On the illustrative WECC window, aggregate energy across uncertain machines frequently exceeds the minimum directional barrier at initialization, limiting prospective interpretation on larger grids.

Discrimination and lead time vary across regimes: Kundur ranks better yet destabilizes faster, while IEEE 39-bus retains longer net lead. CPU reconstruction and IS take 92--217~ms ($S = 24$) and 51--454~ms ($N_{\mathrm{IS}} = 128$, 32\%--65\% probes); positive physical lead can persist even when latency exceeds $T_f$, favoring upstream prioritization before time-domain analysis. Limits include known admittance, COI-frame PMUs, 50 samples/s on 60~Hz grids, classical machines, limited jump-index recovery, converter dynamics \cite{wang2026mambamoe}, and field deployment.

\section{Conclusion}

This paper proposes a structure-preserving probabilistic graph neural operator and directional importance sampler for dynamic state estimation and stability screening under heavy-tailed disturbances. Intrinsic reduced-coordinate parameterization supports transferable reconstruction with discrete electromechanical consistency. Predictive coverage remains sensitive to mismatch, and heterogeneous errors limit finite-window disturbance recovery. Directional sampling and analytically centered control variates improve the computational efficiency of crossing-probability estimation across nominal and rare-event regimes. Posterior dispersion and forecast discrepancy can substantially alter crossing risk despite similar conditional estimates from reconstructed and oracle states. These findings motivate evaluating uncertainty, forecast fidelity, and latency jointly for upstream contingency prioritization.

\appendices

\section{Mathematical Proofs and Proposal Specifications}

1) Reduced trajectory Jacobian \eqref{eq:coi_logdet}--\eqref{eq:path_logdet}: Embed $\mathbf{P}\mathbf{E}$ in $\mathbf{R}_{\mathrm{COI}} := [\mathbf{Q},\, \mathbf{u}] \in O(N_g)$ with $\mathbf{u} := \mathbf{w}_m / \|\mathbf{w}_m\|_2$. Transforming $\mathbf{A}_+ := \mathbf{P}\mathbf{E} + \mathbf{1}_{N_g}\mathbf{u}^\top$ by $\mathbf{R}_{\mathrm{COI}}$ gives block upper-triangular blocks $\mathbf{J}_{\delta,0}$ and $\|\mathbf{w}_m\|_2^{-1}$; the matrix determinant lemma gives $\det\mathbf{J}_{\delta,0} = \det(\mathbf{E})\,\mathbf{w}_m^\top\mathbf{E}^{-1}\mathbf{1}_{N_g}$, proving \eqref{eq:coi_logdet}. Lower-triangular $\partial\boldsymbol{\omega}_{1:K}/\partial\Delta\mathbf{u}_{1:K}$ with diagonal blocks $\mathbf{M}_d^{-1}$ proves \eqref{eq:path_logdet}. Double-precision autodiff confirms the full reduced log-determinant ($\epsilon_J \le 2.8{\times}10^{-14}$); separate tests confirm $\mathbf{Q}' = \boldsymbol{\Pi}\mathbf{Q}\mathbf{O}$ and derotation ($<10^{-7}$~rad).

2) Proposal parameters: Set $\rho_g := 4/\max(4,N_g)$ with nominal $n_{0,\mathrm{blk}} = \lceil(1-\eta)N_{\mathrm{blk}}\rceil$ ($\lfloor n_{0,\mathrm{blk}}/2\rfloor$ pairs; 1 unpaired if odd), rank-2 $n_{2,\mathrm{blk}} = \round[0.25\,\rho_g^{0.25}(N_{\mathrm{blk}}-n_{0,\mathrm{blk}})]$, and $n_{1,\mathrm{blk}} = N_{\mathrm{blk}}-n_{0,\mathrm{blk}}-n_{2,\mathrm{blk}}$. Let $\zeta_d^\pm := (z_{\mathrm{crit},d}^\pm)^{-\nu_Z}$ with sum $\zeta_d := \zeta_d^+ + \zeta_d^-$ and $p_d^+ := \clip(\zeta_d^+/\zeta_d,\, 0.12,\, 0.88)$. Set $k_{\mathrm{top}} := \min\{\max(8, 2N_g),\, D_{\mathrm{fut}}\}$ and $N_{\mathrm{pair}} := \min\{\max(16, 2N_g),\, \tbinom{k_{\mathrm{top}}}{2}\}$; top-$N_{\mathrm{pair}}$ pairs use $\varpi_{ab} \propto \pi_a \pi_b (1 + 0.5\,\mathbb{I}\{g_a = g_b\})$. Student-$t$ ($\nu_q = 1.35$) rank-1 scales are $\mu_{1,d}^\pm = \pm 1.20\,\rho_g^{0.16} z_{\mathrm{crit},d}^\pm$ and $s_{1,d}^\pm = \max\{1.5,\, 0.75\,\rho_g^{0.20} z_{\mathrm{crit},d}^\pm\}$; rank-2 scales by $0.55$ and $0.75$.

3) Coherent union probability \eqref{eq:union_survival}: Partition each step into core $I_{g,k}^0 := (-\tau_2 z_{\mathrm{crit},g,k}^-,\, \tau_2 z_{\mathrm{crit},g,k}^+)$ and annuli $I_{g,k}^\pm$ between $\pm\tau_2 z_{\mathrm{crit},g,k}^\pm$ and $\pm\tau_1 z_{\mathrm{crit},g,k}^\pm$. Generator $g$ survives if and only if every $z_{g,k}$ stays within these sets with at most one visit per annulus. Since $\sum_{k \ne \ell}\rho_{g,k}^+\rho_{g,\ell}^- = S_g^+ S_g^- - \Xi_g$, summing \mbox{zero-,} \mbox{single-,} and double-excursion terms and factoring $R_g$ gives \eqref{eq:union_survival}.

4) Cross-fitted unbiasedness \eqref{eq:cv_est}: Since each $q_m$ is preserved, exact block fractions give $\sum_{m=0}^{2} \bar{\eta}_m \mathbb{E}_{q_m}[w_{\mathrm{BJP}} f] = \mathbb{E}_{p_Z}[f]$. Choosing $f \in \{1, I_\Phi, Y\}$ gives $\mathbb{E}[\bar{\mathbf{c}}_b] = \mathbf{0}$ and $\mathbb{E}[\overline{wY}_b] = P_{\mathrm{cross}}(\widehat{\mathbf{x}}_K)$. By block independence, $\mathbb{E}[\widehat{\boldsymbol{\beta}}_B^\top \bar{\mathbf{c}}_A] = \mathbb{E}[\widehat{\boldsymbol{\beta}}_B]^\top \mathbb{E}[\bar{\mathbf{c}}_A] = 0$, and symmetrically with $(A, B)$ swapped, proving $\mathbb{E}[\widehat{P}_{\mathrm{raw}}] = P_{\mathrm{cross}}(\widehat{\mathbf{x}}_K)$. \hfill $\square$

\section*{Acknowledgments}

Google Gemini assisted with language editing, formatting, and code. The authors verified all derivations, experiments, and claims and take full responsibility.

\balancerefs
\bibliographystyle{IEEEtran}
\bibliography{references}

\end{document}